\documentclass{article}
\usepackage{iclr2027_conference,times}

\usepackage{amsmath,amsfonts,bm}

\def\eqref#1{equation~\ref{#1}}

\def\1{\bm{1}}

\DeclareMathAlphabet{\mathsfit}{\encodingdefault}{\sfdefault}{m}{sl}
\SetMathAlphabet{\mathsfit}{bold}{\encodingdefault}{\sfdefault}{bx}{n}

\usepackage{amsmath,amssymb}
\usepackage{hyperref}
\hypersetup{hidelinks}
\usepackage{url}
\usepackage{graphicx}
\usepackage{makecell}
\usepackage{booktabs}
\usepackage{multirow}
\usepackage{float}
\usepackage{enumitem}
\usepackage{xspace}
\usepackage{subcaption}
\usepackage[table]{xcolor}
\definecolor{ourskyblue}{RGB}{224,238,249}

\usepackage{wrapfig}

\newcommand{\ours}{\textsc{Invar}\xspace}
\newcommand{\nodata}{--}

\title{INVAR: Randomization-Invariant Visual Representations for
Zero-Shot Sim-to-Real}

\author{%
\small\bfseries Sunshine Jiang\textsuperscript{1,2}, Shuo Cheng\textsuperscript{1,4}, Francois Robert Hogan\textsuperscript{1}, Matthew Chang\textsuperscript{1}, Tingfan Wu\textsuperscript{1},\\
\small\bfseries Jitendra Malik\textsuperscript{1,3}, Karen Liu\textsuperscript{1,2}, Nur Muhammad Mahi Shafiullah\textsuperscript{1,3}, Akash Sharma\textsuperscript{1}\\[4pt]
\small\normalfont \textsuperscript{1}Amazon FAR\quad \textsuperscript{2}Stanford University\quad \textsuperscript{3}UC Berkeley\quad \textsuperscript{4}Georgia Tech\\[2pt]
\footnotesize\normalfont\itshape Work done during an internship at Amazon FAR.%
}

\iclrfinalcopy
\begin{document}
\maketitle
\lhead{Preprint}
\begin{figure}[h]
\begin{center}
\includegraphics[width=\linewidth]{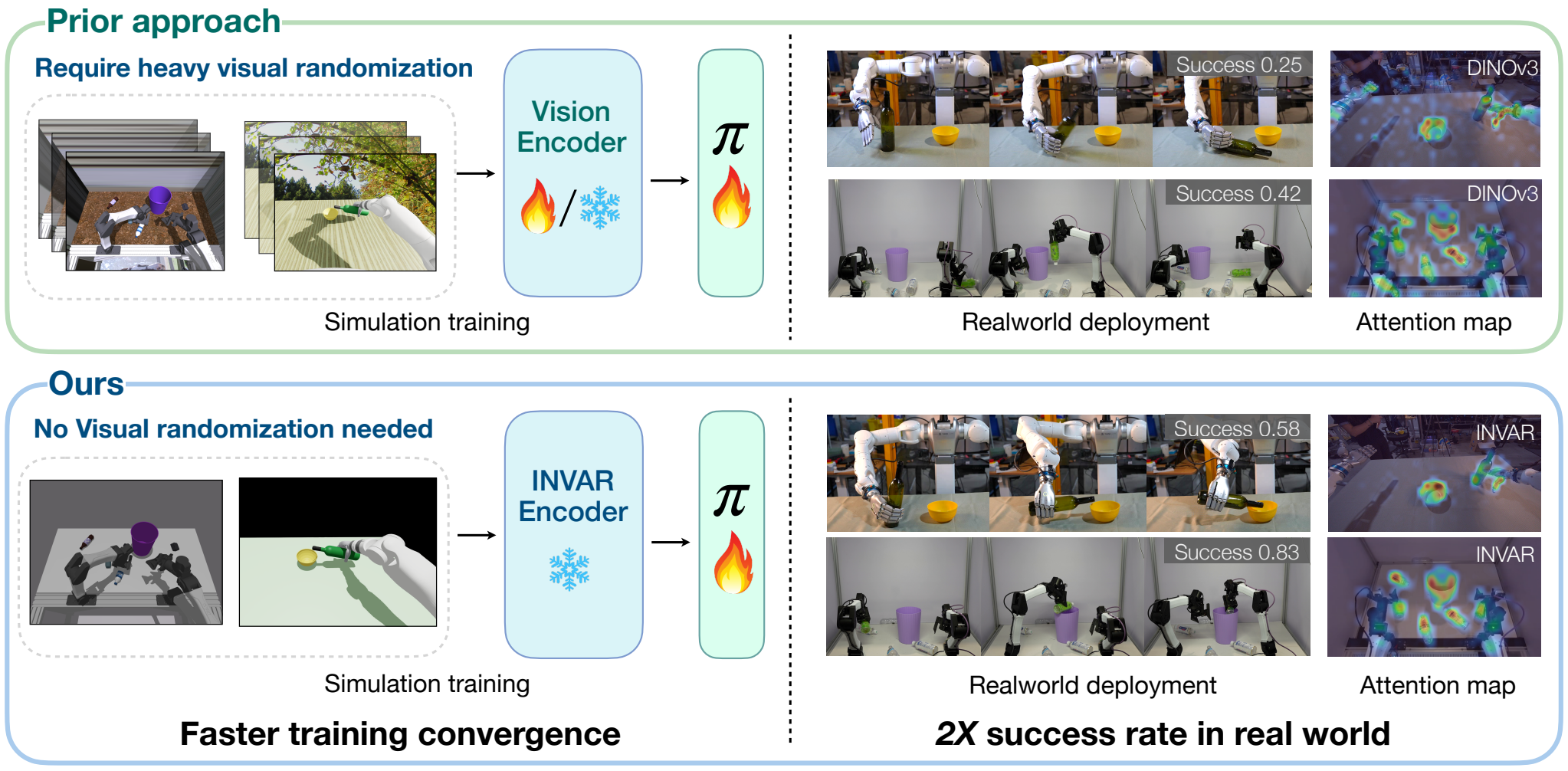}\vspace{-1em}
\end{center}
\caption{
Prior sim-to-real approaches regenerate randomized simulation data and relearn visual invariance per new task. \textbf{\ours instead learns a task-agnostic, randomization-invariant visual representation once, enabling policy training on clean (nominal) simulation data with a frozen encoder.}
The resulting policies converge faster and achieve $2\times$ higher real-world success across our dexterous-hand and parallel-gripper evaluations, while maintaining task-relevant attention under sim-to-real appearance shift. \vspace{-1em}
}
\label{fig:teaser}
\end{figure}

\begin{abstract}\vspace{-1em}
Humans know to act consistently across real and simulated environments because they can abstract away visual appearance to what matters for the task. 
Can robots achieve similar visual invariance? We present \ours,\footnote{Invar is a nickel--iron alloy prized for holding its
dimensions across a wide temperature range; our encoder holds its representation
across a wide range of rendering conditions.} a visual representation for \emph{zero-shot}
sim-to-real transfer. While classic sim-to-real methods rely on task-specific domain randomization (DR) to train visual encoders and action policies, \ours distills diverse simulation randomizations into an \emph{invariant} visual encoder that is self-supervised and scalable. It leverages self-distillation over an unlabeled corpus of simulated play data and robot rollouts without requiring real-world images during representation learning. A policy trained purely on nominal simulation data with a frozen \ours encoder transfers zero-shot to the real world. \ours nearly doubles the success rate of identical policies built on state-of-the-art pretrained encoders trained with standard DR, across both dexterous manipulation (0.61 vs. 0.30 mean success) and parallel-gripper manipulation (0.65 vs. 0.32). These results demonstrate that decoupling visual invariance into a task-agnostic encoder unlocks scalable, zero-shot sim-to-real transfer, similar to humans. Our website is available at \url{https://xinyunsunshine.github.io/INVAR/}. \vspace{-1em}
\end{abstract}

\section{Introduction}\vspace{-1em}
\label{sec:intro}

Simulation provides virtually unlimited interaction data at a marginal cost decoupled from physical robot-hours. However, visual sim-to-real transfer remains bottlenecked by appearance discrepancies. Policies that operate on raw pixels overfit to rendering artifacts such as lighting, material shaders, and background textures, cues that immediately go out-of-distribution (OOD) with physical cameras.

The standard remedy is domain randomization (DR) \citep{tobin2017domain} which varies visual nuisance parameters during policy training so that the real world reads as another in-distribution draw. While effective, it is inefficient for policy optimization. Every new policy must independently 
re-discover and re-learn visual invariances from scratch. It compounds 
\emph{optimization difficulty}, policy capacity is split between learning control and marginalizing over a high-variance visual input distribution. 
Finally, the learned invariance is coupled to task-specific weights 
and discarded with the policy. 

In this work, we leverage a property unique to physics simulators that image datasets cannot replicate: the ability to generate paired renders from the exact same underlying state. Standard self-supervised learning (SSL) frameworks rely on heuristic augmentations such as random crops, color jitter, and Gaussian blur, to approximate visual equivalence \citep{caron2021emerging,oquab2024dinov2, simeoni2025dinov3}. A simulator, however, does not need to approximate. By fixing state $s$ and rendering it under nominal parameters, visually aligned to match real-world conditions versus randomized variations,
 the resulting image pair differs exclusively along the nuisance dimensions the encoder ought to discard. This provides exact supervision without task labels, rewards, or expensive real-world robot data collection.

\ours utilizes these paired renders as a training signal for 
representation learning via asymmetric self-distillation (\S\ref{sec:method}). A teacher network processes the canonical render while a student network processes the randomized render. Pulling the student embedding toward the teacher's embedding maps randomized visual inputs into a canonical representation space. By optimizing this objective over ${\approx}6.3$M render pairs across three simulated embodiments (\S\ref{sec:method-data}), we adapt a general vision backbone (e.g., DINOv3~\citep{simeoni2025dinov3}) to map its semantic priors into a representation space invariant to visual randomization, without any task supervision. 
Once pre-trained, the encoder is frozen, and visual DR can be completely removed for downstream control learning: policies are trained via simple behavior cloning in simulation.
Crucially, this turns visual randomization from a per-policy requirement into a one-time representation-learning cost: the randomized simulation corpus is generated once, and the resulting encoder can be reused across downstream tasks trained only on nominal simulation.

In zero-shot real-world evaluation, policies using a frozen \ours encoder trained only on clean simulation data achieve roughly $2\times$ the success rate of state-of-the-art general-purpose and manipulation-specific baselines trained with domain randomization. On 22-DoF Sharpa dexterous hand manipulation tasks, \ours achieves a 0.61 mean success rate, a $2.0\times$ improvement over the strongest baseline evaluated on all six (0.30). On bimanual parallel-gripper manipulation tasks, \ours reaches 0.65 versus 0.32 (\S\ref{sec:exp-main}). Notably, \ours also outperforms a manipulation-specific encoder with over $10\times$ its parameter count. \ours also accelerates downstream policy learning, reaching 90\% of peak performance about $1.5\times$ faster than the fastest baseline. 
Qualitative analysis further shows that  \ours is robust to visual distractions and maintains consistent representations across the sim-to-real gap (\S\ref{sec:exp-analysis}).
Together, these results suggest that our mechanism for learning visual invariance improves both policy optimization and sim-to-real transfer.

Our contributions are:
\begin{itemize}[leftmargin=1.2em, nosep]
\item \textbf{Domain randomization as self-supervision.} We reframe DR from a policy learning regularizer into a
view-generation mechanism for representation learning, replacing heuristic image augmentations with state-matched re-renders.
\item \textbf{Scalable, task-agnostic visual invariance.}
We pre-train \ours once across three simulated embodiments without task supervision or real-robot data.
By confining visual randomization to a one-time pretraining stage, the same frozen encoder can be reused across downstream policies trained on nominal simulation, amortizing the cost of learning visual 
robustness across tasks.

\item \textbf{Competitive zero-shot sim-to-real transfer performance.} Policies using the frozen \ours backbone roughly double the real-robot success rates of prior general and manipulation-specific encoders across dexterous grasping and bimanual manipulation.
\end{itemize}\vspace{-1em}

\section{Related work}\vspace{-1em}
\subsection{Domain Randomization}\vspace{-1em}
Domain randomization (DR) remains the de facto mechanism for visual sim-to-real transfer \citep{tobin2017domain, sadeghi2016cad2rl}. While system-scale DR has driven landmark results in dexterous \citep{akkaya2019solving, chen2023visual} and bimanual manipulation~\citep{chen2025robotwin}, deploying it at the policy level has remained inefficient. The network must dedicate capacity to simultaneously solve control and re-discover ignoring task-irrelevant features. Further, this invariance is \emph{ephemeral} and discarded with the policy. In this paper, we argue that DR is fundamentally a representation-learning tool but masquerades as a policy regularizer.
\subsection{Visual Invariance Learning for Control}\vspace{-0.5em}
Prior work reduces visual domain gaps through image translation (RCAN; \citealp{james2019sim}), which requires a generator at inference, or task-specific consistency learning (SODA; \citealp{hansen2021softda}). In contrast, \ours pretrains a task-agnostic encoder on state-matched simulator renders and reuses it across tasks and embodiments, eliminating repeated visual adaptation and enabling efficient policy training on clean simulation data.\vspace{-1em}

\subsection{Visual Pretraining}\vspace{-0.5em}
To bypass sample-inefficient policy training, recent paradigms rely on visual pretraining~\citep{nair2023r3m, xiao2022masked}. General foundation models like DINOv3~\citep{simeoni2025dinov3} provide rich semantic priors but lack the invariances required for robot control. Action-centric models like CAIP~\cite{sharma2026caip} attempt to bridge this by aligning egocentric human video with 3D hand poses via contrastive learning. However, relying on human datasets to learn visual representations entangles learning visual robustness with learning human-to-robot kinematic correspondence. Rather than use out-of-domain human data to heuristically guess at visual invariance, our approach directly solves the sim-to-real appearance gap. Other works~\cite{radford2021learning,yu2024natural} use natural language supervision to create appearance invariance. These approaches can learn sim-to-real invariant features but may lose task relevant information by compressing visual content into language. By finetuning DINOv3 via self-distillation on simulator-generated exact correspondence pairs, we map general visual features into an invariant state space for robot embodiments—achieving zero-shot sim-to-real transfer without needing human action proxies.\vspace{-1em}
\subsection{Self Distillation and Privileged Supervision}\vspace{-0.5em}
Self distillation is standard in self-supervised learning \citep{grill2020bootstrap, chen2021exploring}, and privileged teacher-student frameworks are ubiquitous in robot sim-to-real transfer \citep{pinto2017asymmetric, chen2026ptld, lee2020learning, kumar2021rma}. However, standard robot distillation typically maps privileged low-dimensional simulator or sensor states (e.g., object poses, masses, or friction coefficients) into visual or latent policies \citep{kumar2021rma, chen2026ptld}. Our architecture is intra-modal (vision-to-vision) and trained independent of control. Rather than passing down privileged physics parameters to guide control, the teacher network processes canonical visual renders to supervise the student’s embedding of randomized renders. This decoupling ensures the learned representation remains task-agnostic. \ours provides a canonical visual state to downstream BC policies, requiring neither rewards during pretraining nor privileged state estimators at inference.\vspace{-1em}
\subsection{Sim-to-Real Dexterous Manipulation}\vspace{-0.5em}
Visual sim-to-real transfer in dexterous manipulation is challenging; severe self-occlusions and complex geometry routinely collapse standard encoders, historically forcing reliance on massive DR \citep{akkaya2019solving, chen2023visual}. Recent real-world distillation architectures bypass this failure by aligning representations directly in the real world. For instance, Privileged Tactile Latent Distillation (PTLD)~\cite{chen2026ptld} bridges the tactile domain gap via real-world distillation. However, this merely shifts the bottleneck, as it still requires per-task physical data collection. In contrast, by learning visual invariance from paired simulator renders, we resolve the appearance gap. Our results, ($1.8\times$ improvement) over action-centric priors~\citep{sharma2026caip}, demonstrate that constructing invariance in simulation offers a scalable path for purely vision-based dexterity than relying on per-task DR or physical data collection.\vspace{-1em}

\section{Method}
\label{sec:method}
\begin{figure}[t]
\begin{center}
\includegraphics[width=\linewidth]{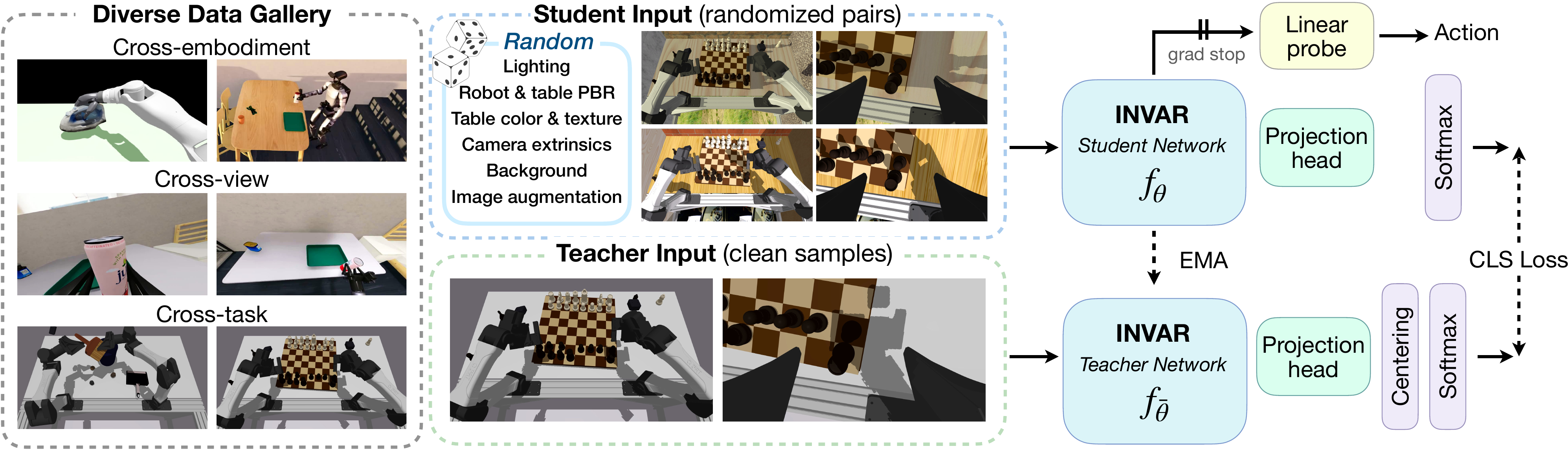}
\end{center}
\caption{
\textbf{\ours self-distillation.} \ours learns generalizable visual representations from state-matched renders across three robot embodiments (dexterous hand, parallel gripper, humanoid), diverse tasks, and camera views. A student network processes visually randomized views and minimizes a CLS self-distillation loss against an EMA teacher receiving clean renders. A detached linear action probe monitors action-relevant features without updating the encoder.\vspace{-1em}\label{fig:method}}
\end{figure}

\ours formulates DR as a structured objective for representation learning (Fig.~\ref{fig:method}). We construct a pretraining dataset of paired observations, extracting both a canonical \emph{clean} render and a domain-randomized render from identical underlying simulator states. Through a self-distillation objective (\S\ref{sec:method-ssl}), we align these pairs to enforce an encoder representation that is invariant to visual perturbations parameterized by the DR distribution. The pretraining corpus aggregates these paired observations across three simulated embodiments (\S\ref{sec:method-data}), and we select checkpoints with a linear action probe (\S\ref{sec:method-probes}). For downstream evaluation, the pretrained encoder is frozen, and a behavior-cloning (BC) policy is trained entirely with the invariant feature space (\S\ref{sec:experiments}, Appendix~\ref{app:policy_training}).

\subsection{Self-distillation for representation learning}
\label{sec:method-ssl}

Self-distillation \citep{grill2020byol,caron2021emerging,baevski2022data2vec} trains a student encoder $f_{\theta}$ to match the output of an exponential moving average (EMA) teacher $f_{\bar\theta}$. Given two views $v_{s}$ and $v_{t}$ of a training sample, the objective minimizes the difference between their respective projections:
\begin{align}
    \min_{\theta}\; \mathbb{E}_{(v_{t},\,v_{s})}\, \ell\Big(h_{\theta}\big(f_{\theta}(v_{s})\big),\; \operatorname{sg}\big[h_{\bar\theta}\big(f_{\bar\theta}(v_{t})\big)\big]\Big). \label{eq:ssl}
\end{align}
To prevent representational collapse, this formulation relies on the stop-gradient operator $\operatorname{sg}[\cdot]$, EMA weight updates, and centering of teacher outputs \citep{caron2021emerging}. The two views inherently play asymmetric roles. The teacher typically receives the more informative view, such as global crops in DINO \citep{caron2021emerging} or the unmasked signal in masked distillation \citep{zhou2022ibot,baevski2022data2vec,sharma2025sparshskin}. Importantly, the invariances acquired by the encoder are dictated by the view-generation process. In standard visual SSL, views are generated via stochastic augmentations of an image 
(i.e. random cropping, color jitter) forcing the model to learn representations invariant to those specific transformations \citep{caron2021emerging,oquab2024dinov2}.

\ours keeps Eq.~\ref{eq:ssl} unchanged but redefines the view-generating process. Instead of images, our training samples are simulator states $s$. By sampling visual DR parameters $\omega\sim\Omega$ (see Fig.~\ref{fig:method}), a renderer $R$ produces a canonical appearance $v_{t}=R(s,\omega_{0})$ and a randomized appearance $v_{s}=R(s,\omega)$ of the \emph{same} geometry. 
Unlike standard DINO where some views are seen by both the teacher and student, in our formulation the teacher receives only clean renders, and the student receives only domain randomized renders. 
Optimizing Eq.~\ref{eq:ssl} pulls the embedding of every randomized view toward its canonical counterpart, enforcing $f(R(s,\omega))\approx f(R(s,\omega_{0}))$ for all $\omega$. This yields a representation invariant to the simulator family of visual DR, learned without task labels, rewards, or real robot data collection.

We use DINO prototype cross-entropy loss
\citep{caron2021emerging}, fine-tuning a pretrained DINOv3
ViT-S+/16 backbone (28.7M parameters) \citep{simeoni2025dinov3} rather than
training from scratch.
From each frame we take $T{=}2$ teacher crops of the clean render and $S{=}8$
student crops of the randomized render (\S\ref{sec:method-data}) and apply the
loss to every teacher--student pair:
\begin{equation}
\label{eq:cls}
\mathcal{L}_{\mathrm{cls}}
=\frac{1}{TS}\sum_{i=1}^{T}\sum_{j=1}^{S}
H\big(P_{\bar\theta}(v_{t}^{(i)}),\,P_{\theta}(v_{s}^{(j)})\big),
\end{equation}
where $H$ is cross-entropy and $P_{\bar\theta}$, $P_{\theta}$ are the teacher
and student softmax distributions over $K{=}65{,}536$ prototypes. The
teacher output distribution is centered and sharpened as in DINO. A single projection head is shared
across domains. Further details are listed in Tab.~\ref{tab:impl} (Appendix~\ref{app:impl}).

\subsection{Pretraining data}
\label{sec:method-data}
Our training corpus comprises clean--randomized image pairs across three simulated embodiments, requiring no task labels; exact episode and pair counts are detailed in Tab.~\ref{tab:corpus} (Appendix~\ref{app:impl}).
\begin{itemize}[leftmargin=1.2em, nosep]
\item \textbf{Dexterous grasping.} A 22-DoF SHARPA hand mounted on a 7-DoF Tianji arm grasps 20 household objects within IsaacLab (the environment used in \S\ref{sec:exp-dex}), observed via a head camera. Trajectories are play data from a trained RL grasping policy: for each object, we roll out the policy checkpoint and replay them across randomized object poses keeping both successful and failed episodes; the encoder learns appearance invariance rather than the task, so failures are as useful as successes.
\item \textbf{Parallel-gripper manipulation.} We utilize the bimanual parallel-jaw station, simulator, and episode data from ABC \citep{abc2026}. Recorded episodes of five tabletop tasks in MuJoCo/MJWarp (\S\ref{sec:exp-abc}) are kinematically replayed and re-rendered under both appearance conditions from three camera viewpoints (one overhead, two wrist) using Isaac Renderer.
\item \textbf{Humanoid loco-manipulation.} This domain features egocentric clips of a Unitree G1 transporting objects in reconstructed scenes, sourced from the VLK dataset \citep{wang2026vlk}. The G1 is equipped with a gripper and observed by head and wrist cameras. Clips are rendered in a nominal appearance alongside three re-lit variants. The nominal variant serves as the teacher view.
\end{itemize}

In total, the corpus contains ${\approx}6.3$M pairs (12.6M rendered frames). The pretraining data is strictly disjoint from downstream evaluation: none of the 20 grasp objects or five ABC pretraining tasks appear in \S\ref{sec:experiments}, which evaluates novel objects and tasks on the pretrained embodiments and transfer to an unseen Franka arm and a held-out parallel-gripper morphology (\S\ref{sec:cross_embodiment_transfer}). Humanoid evaluation is qualitative (Appendix~\ref{app:cross_embodiment_attention}). Because all pretraining data are generated entirely in simulation, the corpus can be produced without real-robot data collection and scaled efficiently across additional embodiments, tasks, and visual conditions.
\vspace{-1em}

\begin{wrapfigure}{r}{0.5\textwidth}\vspace{-1em}
    \centering
    \includegraphics[width=0.48\linewidth]{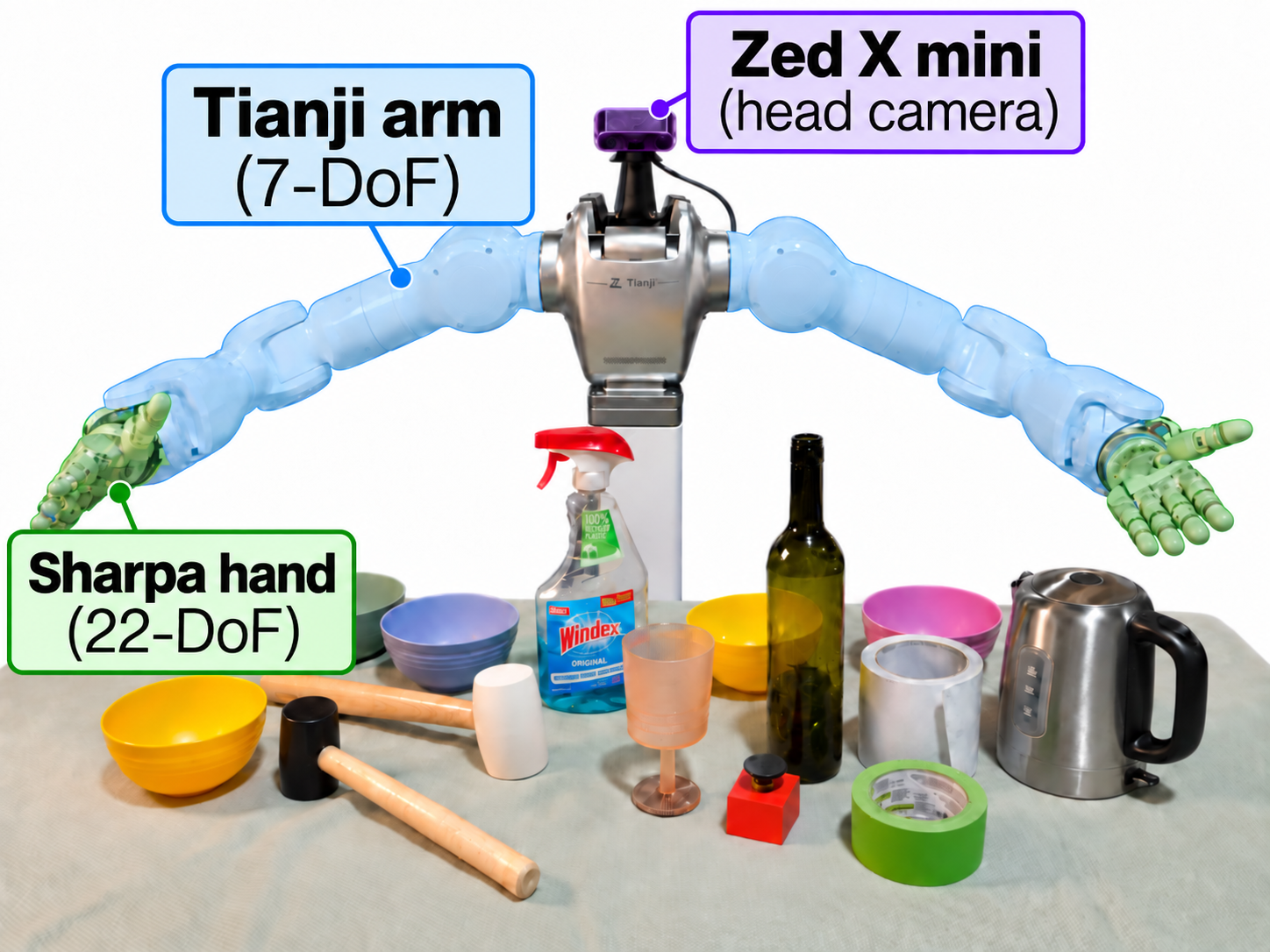}%
    \hfill
    \includegraphics[width=0.48\linewidth]{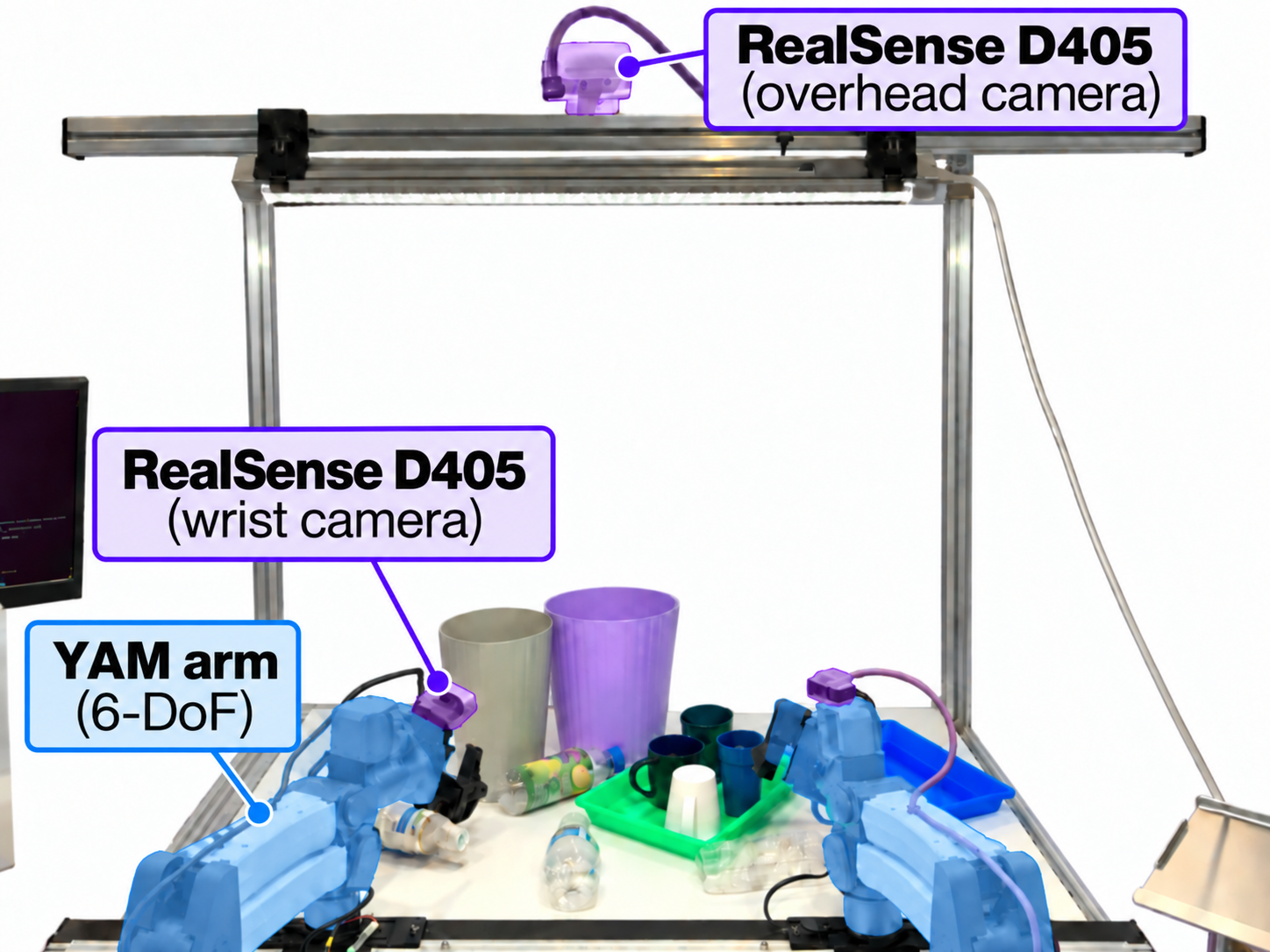}
    \caption{\textbf{Real-world setups.} Dexterous-hand platform and bimanual parallel-gripper platform.}
    \label{fig:setups}\vspace{-1em}
\end{wrapfigure}
\paragraph{Randomization and cropping.}
Render-time randomization (Fig.~\ref{fig:method}) leaves scene geometry and the manipulated object's appearance untouched. At \emph{train time}, student crops undergo additional augmentations: a segmentation-guided background swap (using a random photograph \citep{everingham2010pascal}, solid color, or noise, without replacing robot or object pixels) and photometric augmentations.
All views are generated as random resized crops, recentered to ensure the manipulated object remains in view.\vspace{-1em}

\section{Experiments}\vspace{-1em}
\label{sec:experiments}
We evaluate Behavioral Cloning (BC) policies trained with frozen \ours visual encoder across real-world setups and unseen embodiments. Our experimental evaluation is structured into four parts:

\begin{enumerate}[leftmargin=1.2em, nosep]
  \item \textbf{Main Experiments} (\S\ref{sec:exp-main}): We address two research questions: (1) Does \ours improve \emph{zero-shot sim-to-real} policy transfer, across robot embodiments, on objects and tasks absent from encoder pretraining? (2) Does \ours accelerate policy training convergence?
  \item \textbf{Cross-Embodiment Transfer} (\S\ref{sec:cross_embodiment_transfer}): We test frozen-encoder transfer to a held-out morphology and an unseen robot configuration.
  \item \textbf{Qualitative Analysis} (\S\ref{sec:exp-analysis}): We investigate the representations learned by \ours to understand the mechanisms driving its transfer capabilities.
  \item \textbf{Ablations} (\S\ref{sec:exp-abl}): We evaluate how performance scales with data diversity and dataset size, we verify compatibility across different network backbones, and we also disentangle scene in-distributionness with explicit DR invariance. 
\end{enumerate}\vspace{-0.5em}
\subsection{Setup}
\label{sec:exp-setup}
\label{sec:exp-dex}
\label{sec:exp-abc}

\paragraph{Robot platform and tasks.}
We evaluate on two real-robot platforms (Fig.~\ref{fig:setups}): a dexterous setup with a Sharpa hand mounted on a Tianji arm, and a bimanual parallel-gripper setup with YAM arms.

\begin{itemize}[leftmargin=1.2em, nosep]
  \item \textbf{Dexterous manipulation suite:}
  We evaluate grasping on five objects not seen during \ours encoder pretraining, together with an additional unseen task
  \emph{pour wine into bowl}.
  Although grasping appears during encoder pretraining on 20 different objects, neither the evaluation objects nor the pouring task appear in the pretraining data.

  \item \textbf{Bimanual parallel-gripper manipulation suite:}
  We evaluate two tasks, \emph{put the bottle in the bin} and \emph{flip the mug}.
  Both the target objects and task concepts are absent from \ours encoder pretraining, which uses five different ABC tasks.
\end{itemize}

Thus, all evaluations test zero-shot transfer to objects not seen during \ours encoder pretraining, while the pouring and parallel-gripper evaluations additionally test transfer to unseen task concepts and motions.
See Appendix~\ref{app:robot_setup} for platform, simulation, and task details (Fig.~\ref{fig:real-tasks} ).\vspace{-1em}
\paragraph{Baselines.}
We benchmark two state-of-the-art pretrained visual encoders:
\textbf{general-purpose} DINOv3~\citep{simeoni2025dinov3} and
\textbf{manipulation-specific} CAIP~\citep{sharma2026caip},
to test whether strong visual pretraining already provides robustness to sim-to-real appearance shifts.

Across these encoders, we vary two factors: whether the visual encoder is frozen or finetuned, and whether the BC policy is trained on nominal or domain-randomized (DR) simulation data.
Policies built on \ours use a frozen encoder and clean simulation data.
All methods use the same downstream BC architecture; further baseline and policy training details are provided in Appendix~\ref{app:policy_training}.
\vspace{-1em}
\paragraph{Evaluation Protocol.} To evaluate robustness, realworld evaluations systematically vary environmental factors including ambient lighting, table textures, object initializations, and background clutter (Fig.~\ref{fig:real-setups}). Simulation success rate is reported under two conditions: \emph{Nominal} (standard non-randomized renders) and \emph{Visual DR} (randomized materials, lighting, background, and camera extrinsics).

\subsection{Main Results}
\label{sec:exp-main}

\begin{figure}[t]
\centering
\makebox[\linewidth][c]{\includegraphics[width=\linewidth]{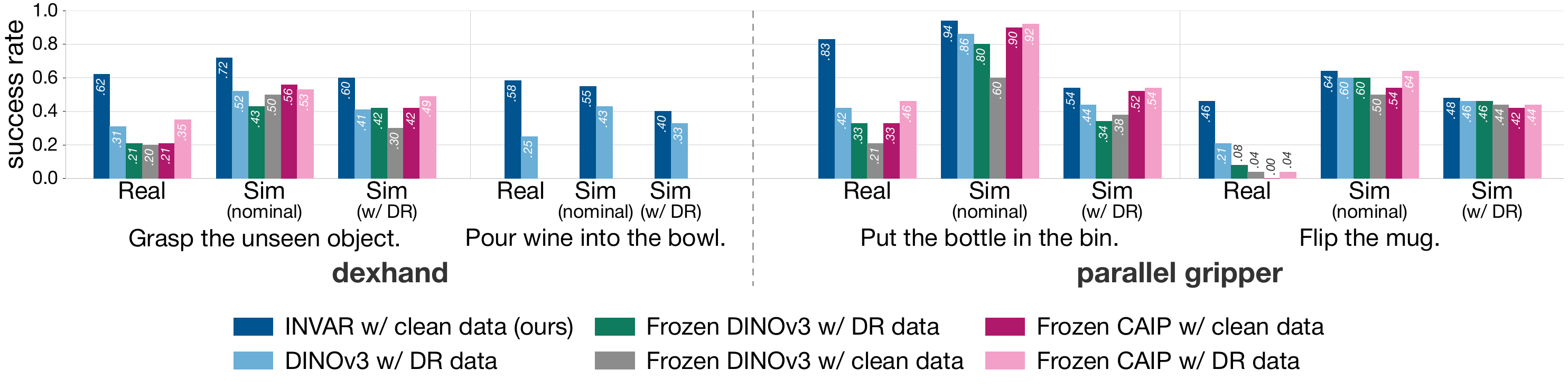}}
\caption{
\textbf{INVAR improves sim-to-real transfer.}
\textit{Left}: dexterous-hand manipulation on five unseen grasping objects and the unseen \emph{pour wine into the bowl} task.
\textit{Right}: bimanual parallel-gripper manipulation on two unseen tasks.
Across both embodiments, \ours achieves roughly $2\times$ the real-world success rate of the strongest baselines, with a smaller advantage in simulation, indicating improved robustness to the sim-to-real visual shift.
Real-world results use 125 rollouts for dexterous grasping (25 per object), 25 for pouring, and 24 per parallel-gripper task, per method. Simulation results use 50 episodes per evaluated checkpoint (full per-object and per-task results in Appendix Tab.~\ref{tab:main-full} and \ref{tab:main-full-gripper}).
\vspace{-1em}
}
\label{fig:main-bars}
\label{fig:dex-bars}
\label{fig:abc-bars}
\label{fig:unseen-task}
\end{figure}

\paragraph{\ours improves zero-shot sim-to-real transfer to unseen objects and tasks across embodiments.}

On the \textbf{dexterous hand}, \ours trained only on nominal simulation data improves over the strongest baseline by $1.8\times$ on grasping, averaged across five objects not seen during encoder training ($0.62$ vs.\ $0.35$, \emph{CAIP w/ DR data}), and by $2.3\times$ on \emph{pour wine into bowl} ($0.58$ vs.\ $0.25$, \emph{DINOv3 w/ DR data}), which requires an unseen manipulation motion of pouring (Fig.~\ref{fig:main-bars}).
On the \textbf{bimanual parallel-gripper} tasks, \ours similarly achieves approximately $2\times$ the mean real-world SR of the strongest baseline, \emph{DINOv3 w/ DR data} ($0.65$ vs.\ $0.32$).
Thus, \ours transfers strongly both to unseen objects and to unseen manipulation behaviors for different embodiments.

We observe that baseline failures are often caused by visually induced misalignment: inaccurate grasps and placements, as well as failed handovers between the two arms. These failures become more frequent under larger appearance shifts, such as moving backgrounds (e.g., a person walking behind the workspace) and changes in lighting. In contrast, \ours remains robust under these visual distractions and maintains more consistent task execution. 
We hypothesize that \ours is less sensitive to these disturbances because its encoder learns a more robust visual representation; we analyze this further in \S\ref{sec:exp-analysis}.

The advantage of \ours is substantially larger on physical hardware than in simulation.
For example, on \emph{put the bottle in the bin}, CAIP nearly matches \ours in nominal simulation ($0.92$ vs.\ $0.94$), but falls far behind in the real world ($0.46$ vs.\ $0.83$). Notably, despite using a manipulation-specific encoder over $10\times$ larger than \ours, CAIP has a much larger sim-to-real performance drop, indicating that \ours is more robust to visual differences between simulation and the real world.

\begin{figure}[t]
\centering
\includegraphics[width=\linewidth,height=0.27\textheight,keepaspectratio]{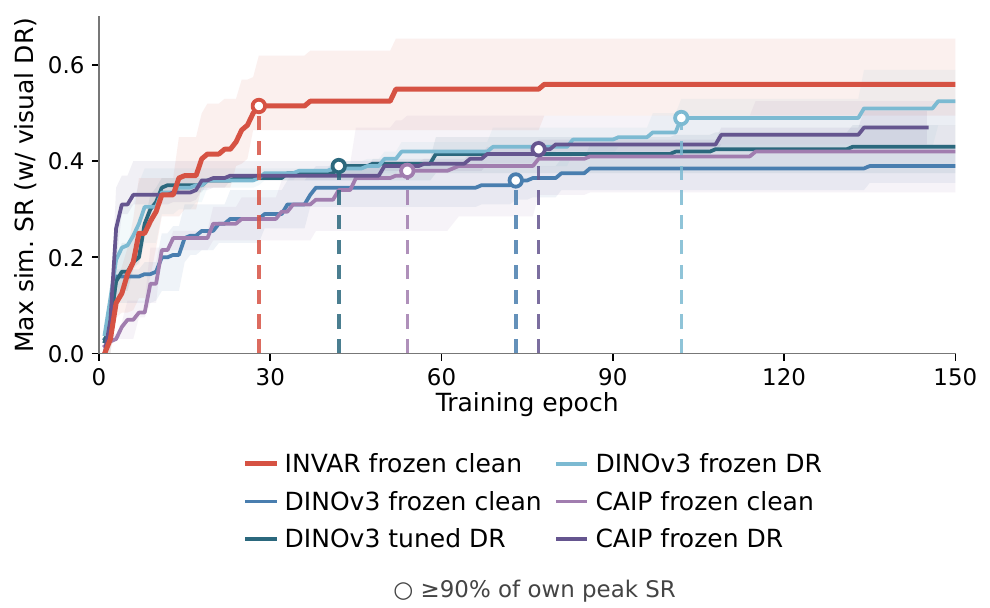}
\caption{\textbf{Downstream policy convergence.} Curves show the best simulation success rate so far under visual domain randomization. Circles mark the first epoch at which each method reaches 90\% of its own peak.}
\label{fig:policy_convergence_curves}
\end{figure}

\paragraph{\ours accelerates policy convergence.}
Across five training runs, \ours reaches 90\% of its own peak performance about $1.5\times$ faster than the fastest baseline (Figure~\ref{fig:policy_convergence_curves}; Appendix~\ref{app:training_convergence}, Table~\ref{tab:dex-convergence}). Using each method's own peak separates convergence speed from final performance. {\ours also reaches common absolute success thresholds sooner (Table~\ref{tab:policy_convergence_absolute}) and requires about half the wall-clock time (Table~\ref{tab:policy_convergence_wall_clock}).}
Notably, \ours also converges faster than frozen baselines trained on either clean or randomized data. This indicates that it is the invariant representation learned by \ours, rather than encoder freezing or clean-data training, that makes downstream policy optimization easier.

\begingroup

\subsection{Cross-Embodiment Transfer}
\label{sec:cross_embodiment_transfer}
\vspace{-2pt}

INVAR transfers to unseen embodiments without additional paired-render pretraining or encoder fine-tuning. In each setting, we reuse the frozen INVAR visual encoder and train only a new action head for each task.

\vspace{-3pt}
\paragraph{Leave-one-out generalization during encoder pre-training.}
We use a frozen INVAR encoder pretrained \textit{exclusively on dexterous hand data}, then train an action head for \textit{bimanual parallel-gripper} bottle placement. INVAR outperforms all baselines in the real world despite never seeing parallel-gripper data during encoder pretraining (Table~\ref{tab:dexhand_gripper_transfer}; encoder attention visualizations are provided in Appendix~\ref{app:cross_embodiment_attention}, Fig.~\ref{fig:cross_attention_gripper}).

\vspace{-3pt}
\paragraph{Unseen embodiment.}
INVAR outperforms both baselines on Franka Square and Stack under visual randomization in simulation (Table~\ref{tab:robot_configuration_transfer}). Neither the Franka arm nor the third-person camera viewpoint appears in encoder pretraining. The visual-DR results provide key evidence that INVAR’s learned visual invariance transfers to unseen tasks and embodiments without encoder adaptation.

\vspace{-3pt}
\paragraph{Qualitative evidence.}
We further visualize attention on unseen Wuji/G1 and Allegro hands, extending beyond tabletop manipulation to humanoid locomanipulation (Appendix~\ref{app:cross_embodiment_attention}, Fig.~\ref{fig:cross_attention}).

\begin{table}[t]
\centering
\begin{minipage}[t]{0.51\linewidth}
\vspace{0pt}

    \captionsetup{font={scriptsize,color=black},labelfont={color=black}}
    \centering
    \scriptsize
    \setlength{\tabcolsep}{2pt}
    \captionof{table}{\textbf{Leave-one-out generalization during encoder pre-training.} 50 sim episodes and 24 real-world rollouts per method. Encoders frozen unless marked fine-tuned. Best/second-best: bold/underlined (including ties).}
    \label{tab:dexhand_gripper_transfer}
    \resizebox{\linewidth}{!}{%
\begin{tabular}{lccc}
        \toprule
        Encoder / policy data & \makecell{Real-world\\SR} & \makecell{Sim SR w/\\visual DR} & \makecell{Nominal\\Sim SR} \\
        \midrule
        \rowcolor{ourskyblue}
        INVAR (ours, full) / clean & \textbf{0.83} & \textbf{0.54} & \textbf{0.94} \\
        \rowcolor{ourskyblue}
        INVAR (ours, dex-only) / clean & \underline{0.67} & \underline{0.52} & 0.90 \\
        \midrule
        DINOv3 / clean & 0.21 & 0.38 & 0.60 \\
        DINOv3 (fine-tuned) / DR & 0.42 & 0.44 & 0.86 \\
        DINOv3 / DR & 0.33 & 0.34 & 0.80 \\
        CAIP / clean & 0.33 & \underline{0.52} & 0.90 \\
        CAIP / DR & 0.46 & \textbf{0.54} & \underline{0.92} \\
        \bottomrule
    \end{tabular}}

\end{minipage}\hfill
\begin{minipage}[t]{0.47\linewidth}
\vspace{0pt}

    \captionsetup{font={scriptsize,color=black},labelfont={color=black}}
    \centering
    \scriptsize
    \setlength{\tabcolsep}{2pt}
    \renewcommand{\arraystretch}{1.25}
    \setlength{\fboxsep}{3pt}
    \captionof{table}{\textbf{Transfer to an unseen Franka arm.} We evaluate each method over 100 simulation episodes per task.}
    \label{tab:robot_configuration_transfer}
    \resizebox{\linewidth}{!}{%
\begin{tabular}{l*{4}{c}}
        \toprule
        & \multicolumn{2}{c}{\includegraphics[width=60pt,height=36pt,keepaspectratio]{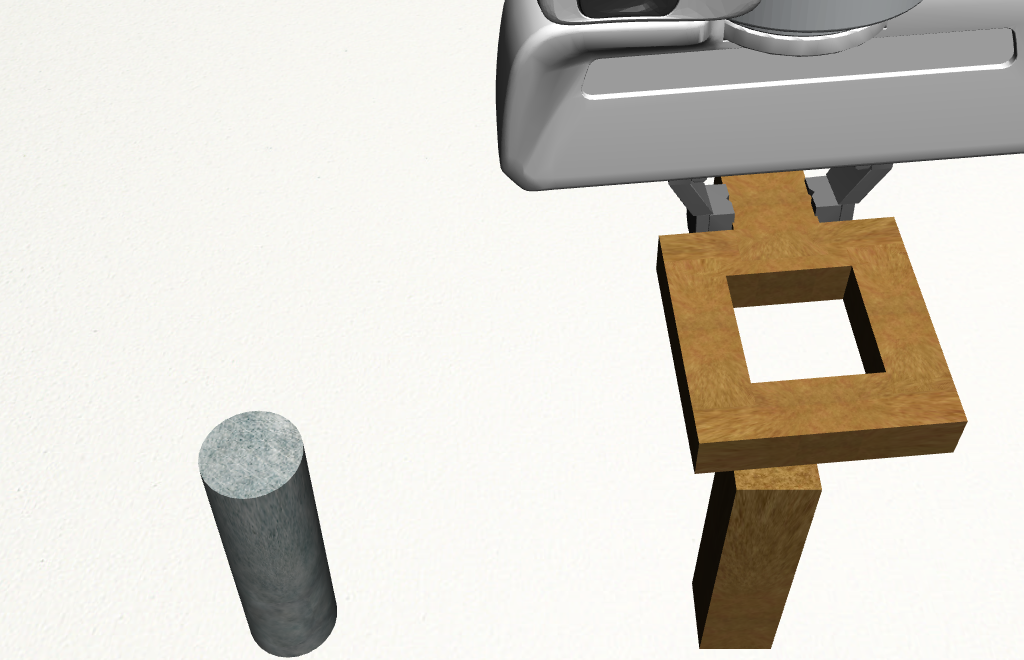}}
        & \multicolumn{2}{c}{\includegraphics[width=60pt,height=36pt,keepaspectratio]{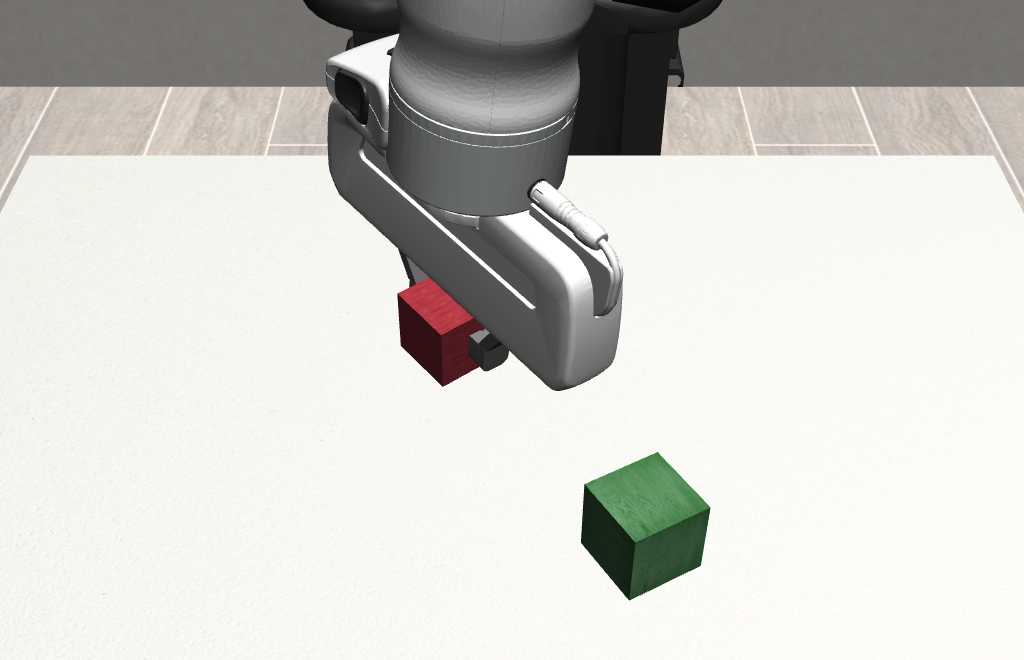}} \\[4pt]
        & \multicolumn{2}{c}{Franka Square}
        & \multicolumn{2}{c}{Franka Stack} \\
        \cmidrule(lr){2-3}\cmidrule(lr){4-5}
        Encoder
        & \makecell{Sim SR w/\\visual DR} & \makecell{Nominal\\Sim SR}
        & \makecell{Sim SR w/\\visual DR} & \makecell{Nominal\\Sim SR} \\
        \midrule
        \rowcolor{ourskyblue}
        INVAR (ours)
        & \textbf{0.76} & \textbf{0.85}
        & \textbf{0.77} & 0.83 \\
        DINOv3
        & 0.70 & 0.83
        & 0.71 & 0.81 \\
        CAIP
        & 0.39 & 0.72
        & 0.49 & \textbf{0.85} \\
        \bottomrule
    \end{tabular}}

\end{minipage}
\end{table}

\endgroup

\subsection{Qualitative Analysis}
\label{sec:exp-analysis}

\begin{figure}[t]
\begin{center}
\includegraphics[width=0.8\linewidth]{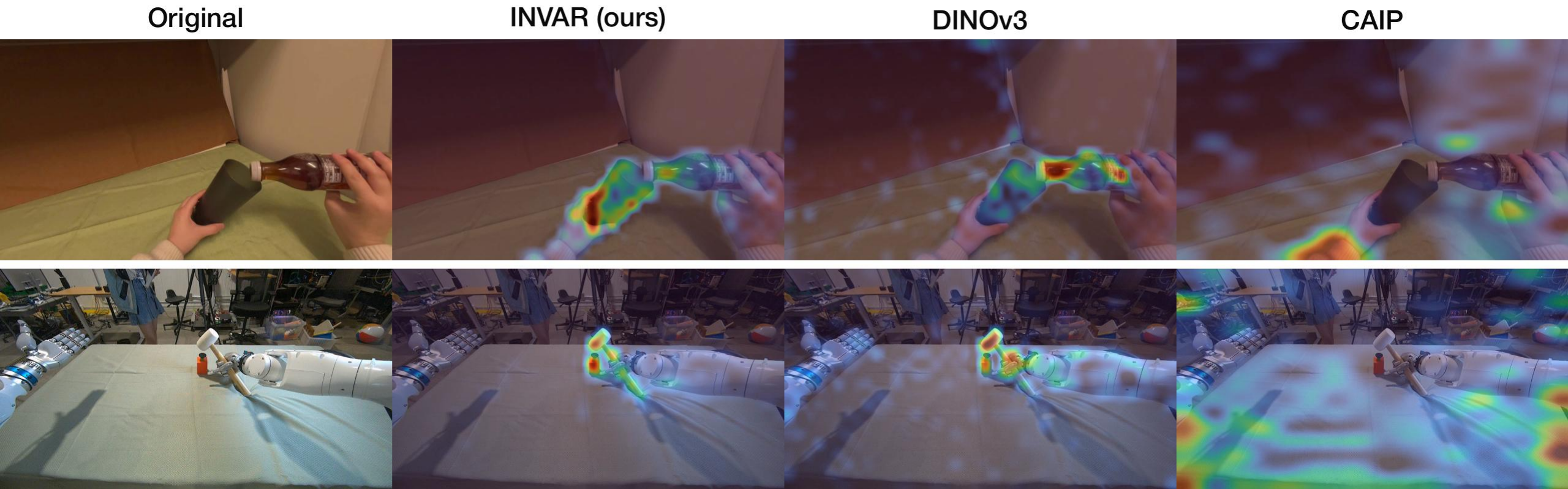}
\end{center}
\caption{
\textbf{Attention maps on out-of-distribution images.}
Last-block CLS attention on an egocentric EgoDex image (top) and a real-world robot deployment image (bottom), neither seen during \ours pretraining.
Columns show the original image and attention maps from \ours, DINOv3, and CAIP overlaid on the input.
\ours concentrates attention on manipulated objects and contact regions, while DINOv3 also attends to background appearance and CAIP remains diffuse.
\vspace{-1em}
}
\label{fig:attn-panels}
\end{figure}

\begin{figure}[t]
\centering
\includegraphics[width=0.8\linewidth]{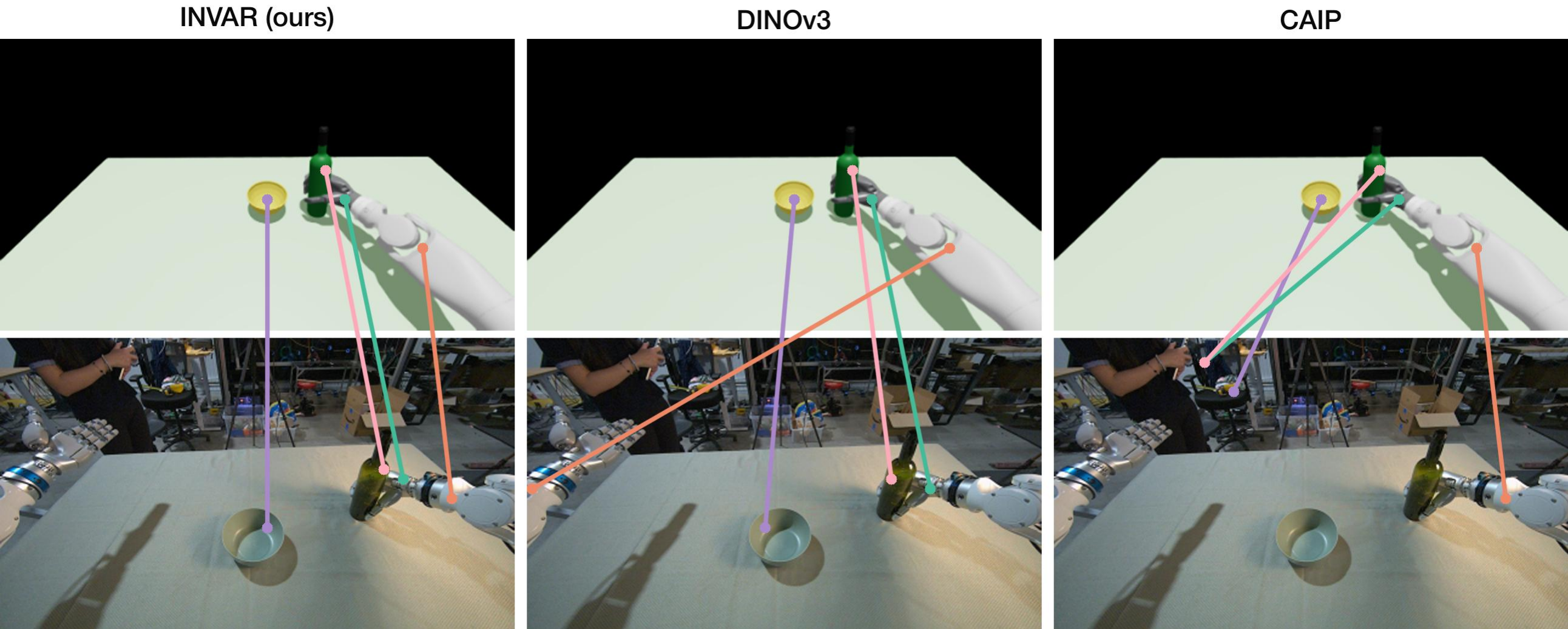}
\caption{
\textbf{Sim-to-real patch correspondence.}
Top: four manipulation-relevant query patches from simulation (bowl, fingertip, bottle, and arm).
Bottom: their nearest-neighbor matches in the real image under cosine similarity in each encoder's patch-feature space.
\ours recovers all correspondences, while DINOv3 confuses robot parts and CAIP maps several queries to background regions.
}
\label{fig:matching-panels}
\end{figure}

To better understand \ours's performance gains, we probe the frozen encoders along
three axes: \emph{where it attends}, \emph{how it organizes scene
appearance}, and \emph{whether the patch features correspond across the
sim-to-real gap}.\vspace{-1em}
\paragraph{Attention on manipulation-relevant structure.}
Fig.~\ref{fig:attn-panels} shows last-block attention on an egocentric human image from EgoDex (CAIP's pretraining domain) and a real-world robot deployment image, both outside \ours's pretraining distribution.
Despite never being trained on human or real-world images, \ours consistently concentrates on the manipulated objects and contact regions (cup and bottle; hammer head, nail block, and fingertips).
In contrast, DINOv3 also allocates substantial attention to background textures, reflections, and lighting, and CAIP remains diffuse even on the egocentric human images it was pretrained on.
This contrast explains why \ours is more robust to lighting changes and background distractors during real-world deployment.
\vspace{-1em}
\paragraph{Robustness to appearance nuisances} The patch-level PCA analysis \citet{oquab2024dinov2} further shows that \ours suppresses task-irrelevant appearance variation while preserving manipulation-relevant structure (Fig.~\ref{fig:pca-panels}). Under \ours, visual nuisances, such as cast shadows and bystanders, merge into the background feature region, leaving only the gripper and manipulated object distinct. In contrast, DINOv3 allocates distinct feature directions to these nuisances, while CAIP yields spatially fragmented representations.\vspace{-1em}
\paragraph{Zero-shot sim-to-real correspondence.} We match manipulation-relevant objects and robot components (e.g., the bowl, bottle, fingertip, and forearm) from a nominal simulation frame to their nearest-neighbor patches in a real deployment frame using encoder feature space cosine similarity. (Fig.~\ref{fig:matching-panels}).
\ours correctly recovers the corresponding object and robot part for all four queries, preserving their identities across the sim-to-real visual shift.
In contrast, DINOv3 confuses robot parts, matching the arm to the opposite arm, while CAIP maps several queries to background regions.
These results suggest that the visual invariances learned by \ours from clean--randomized simulation pairs generalize beyond randomizations in simulation to real-world observations, providing downstream policies with more consistent manipulation-relevant features across the sim-to-real gap.\vspace{-1em}
\paragraph{Positional collapse of masked-patch objectives.} While appending DINOv3's masked-patch (iBOT) loss \citep{zhou2022ibot} to our objective is a natural extension, we find surprisingly, that it degrades dense representations. Training with iBOT leads to significant drops in patch-level metrics, while image-level retention remains stable (Tab.~\ref{tab:probes}). This occurs because fixed-camera visual 
DR makes local patch appearance unpredictable across episodes, forcing iBOT to shortcut to spatial
coordinate prediction (more details at Appendix~\ref{app:position-collapse}). 
\vspace{-1em}

\subsection{Ablations}
\label{sec:exp-abl}
We ablate three primary factors of \ours: (1) \emph{pretraining dataset composition}, (2) \emph{distillation objectives}, and (3) \emph{encoder architecture}. All ablations fix the policy architecture and evaluate frozen encoders across two dexterous grasping tasks (hammer, spray bottle) and one parallel-gripper task (\emph{bottle-in-bin}). Results are reported as averages across three tasks.\vspace{-1em}

\begin{table}[t]
  \centering
  \scriptsize
  \setlength{\tabcolsep}{3pt}
  \renewcommand{\arraystretch}{0.95}
    \caption{\small \textbf{Pretraining data ablation: embodiment diversity and scale.}}
  \label{tab:abl-data}
  \resizebox{\linewidth}{!}{%
  \begin{tabular}{ll|ccc|ccc}
  \toprule
  & & \multicolumn{3}{c|}{\textbf{Dexterous hand}} & \multicolumn{3}{c}{\textbf{Parallel gripper}} \\
  \cmidrule{3-5} \cmidrule{6-8}
  \textbf{axis} & \textbf{corpus} & \textbf{real} & \textbf{sim nominal} & \textbf{sim w/ DR} & \textbf{real} & \textbf{sim nominal} & \textbf{sim w/ DR} \\
  \midrule
  \rowcolor{ourskyblue}
  \ours (ours) & dexterous hand + parallel gripper & $\mathbf{0.84}$ & $\mathbf{0.96}$ & $\mathbf{0.67}$ & $\mathbf{0.83}$ & $0.94$ & $\mathbf{0.54}$ \\
  \rowcolor{ourskyblue}
  & \quad + humanoid & & & & & & \\
  \midrule
  embodiment & dexterous hand + parallel gripper & $0.71$ & $0.84$ & $0.62$ & $0.67$ & $0.92$ & $0.48$ \\
  & dexterous hand / parallel gripper
  & $0.63$ & $\mathbf{0.96}$ & $0.54$ & $0.58$ & $\mathbf{0.96}$ & $0.44$ \\
  \midrule
  data scale & 50\% of pairs & $0.71$ & $0.89$ & $0.63$ & $0.67$ & $0.90$ & $0.46$ \\
  & 25\% of pairs & $0.58$ & $0.90$ & $0.61$ & $0.50$ & $0.94$ & $0.40$ \\
  \bottomrule
  \end{tabular}}
  \vspace{-1em}
\end{table}

\begin{table}[t]
  \scriptsize
  \setlength{\tabcolsep}{2pt}
  \renewcommand{\arraystretch}{0.95}
  \begin{minipage}[t]{0.52\linewidth}
  \centering
  \captionof{table}{\small \textbf{Pretraining data ablation: object and task diversity.} See Figure~\ref{fig:abl-diversity} for the object and task selection of each corpus.}
  \label{tab:abl-diversity}
\resizebox{\linewidth}{!}{%
\begin{tabular}{ll|ccc}
  \toprule
  \textbf{axis} & \textbf{corpus} & \textbf{real} & \textbf{sim nominal} & \textbf{sim w/ DR} \\
  \midrule
  objects, dexterous hand & 20 objects & $\mathbf{0.63}$ & $\mathbf{0.96}$ & $0.54$ \\
  & 10 objects & $0.58$ & $0.88$ & $\mathbf{0.55}$ \\
  & 5 objects & $0.54$ & $0.84$ & $0.52$ \\
  \midrule
  tasks, parallel gripper & 5 tasks & $\mathbf{0.58}$ & $\mathbf{0.96}$ & $0.44$ \\
  & 2 tasks & $0.50$ & $0.94$ & $0.44$ \\
  \bottomrule
  \end{tabular}}
  \end{minipage}\hfill
  \begin{minipage}[t]{0.45\linewidth}
  \centering
  \captionof{table}{\small \textbf{Method ablations: distillation objective, backbone, and policy training data.}}
  \label{tab:abl-234}
\setlength{\tabcolsep}{2pt}
\resizebox{\linewidth}{!}{%
\begin{tabular}{l|ccc}
  \toprule
  \textbf{encoder / policy data} & \textbf{real} & \textbf{sim nominal} & \textbf{sim w/ DR} \\
  \midrule
  \rowcolor{ourskyblue}
  \quad\ours (ours; clean) & $\mathbf{0.84}$ & $0.95$ & $\mathbf{0.61}$ \\
  \midrule
  \multicolumn{4}{@{}l}{\emph{Distillation algorithm}} \\
  \quad symmetric-DR & $0.42$ & $0.94$ & $0.43$ \\
  \midrule
  \multicolumn{4}{@{}l}{\emph{Backbone (ConvNeXt)}} \\
  \quad \ours (ours) w/ clean data & $0.65$ & $\mathbf{0.97}$ & $0.58$ \\
  \quad ConvNeXt w/ DR data & $0.38$ & $0.73$ & $0.39$ \\
  \midrule
  \multicolumn{4}{@{}l}{\emph{Policy training data}} \\
  \quad \ours (ours; DR) & $0.79$ & $0.85$ & $\mathbf{0.61}$ \\
  \bottomrule
  \end{tabular}}
  \end{minipage}
  \vspace{2pt}
\end{table}
\paragraph{Dataset properties governing transfer.} We isolate three axes of the pretraining data (Tab.~\ref{tab:abl-data}--\ref{tab:abl-diversity}):
\begin{itemize}[leftmargin=1.2em, nosep]
\item \emph{Embodiment diversity:} 
At a fixed pretraining budget, broader embodiment diversity substantially improves real-world transfer. On the dexterous platform, success drops from 0.84 with all three embodiments to 0.71 without humanoid data and 0.63 with single-embodiment pretraining; on the parallel-gripper platform, it similarly decreases from 0.83 to 0.67 and 0.58. Notably, although all downstream evaluations are manipulation tasks, adding even a small amount of humanoid loco-manipulation data improves performance on both platforms. This suggests that \textbf{representation pretraining benefits from broad embodiment and scene diversity}, even from embodiments far from the downstream robots.

\item \emph{Task and object diversity:}
At a fixed pretraining budget, increasing within-embodiment diversity from 5 to 20 objects or 2 to 5 tasks yields only modest gains in real-world transfer. Together with the larger gains from multi-embodiment pretraining, this suggests that \textbf{broad cross-embodiment variation may be more valuable than adding semantic diversity within a single embodiment}. 

\item \emph{Dataset scale:} Reducing the pretraining corpus from the full dataset to 50\% and 25\% consistently lowers real-world success on both platforms, indicating that \textbf{physical transfer benefits from scaling representation pretraining data}. Since all pretraining data are simulated, scaling is relatively inexpensive, requiring no additional real-world data collection.

\end{itemize}
Across these ablations, nominal simulation performance remains near saturation and therefore fails to reveal substantial differences in physical transfer.\vspace{-1em}

\paragraph{Asymmetric distillation vs.\ DR exposure.}
Do the transfer gains come from exposure to visually randomized data, or from our asymmetric training objective?
We compare \ours against a \emph{symmetric-DR} ablation that uses the same pretraining data, visual randomization, architecture, and optimization budget.
The ablation derives both teacher and student views from the same randomized render $R(s,\omega)$ {(sharing the same segmentation-guided background replacement when applied)} using standard DINO-style cropping and photometric augmentations.
In contrast, \ours keeps the teacher view clean, $R(s,\omega_0)$, while the student receives the randomized render $R(s,\omega)$ of the same state, explicitly aligning appearance-perturbed observations to a canonical target.
While both methods perform similarly in nominal simulation (0.94 vs.\ 0.95 SR), symmetric DR reduces real-world success from 0.84 to 0.42.
Since data scale, scene content and DR exposure are matched, the gap shows that exposure to randomized data and downstream-like scenes alone is insufficient; the clean-teacher/randomized-student alignment is what encourages appearance-invariant features that improve zero-shot sim-to-real transfer.\vspace{-1em}

\begingroup

\paragraph{Cross-render alignment vs.\ a canonical teacher.}
We independently randomize teacher and student renders of the same state, keeping data, augmentations, and optimization budget fixed. This variant substantially outperforms all baselines in the real world but trails \ours in real-world and randomized simulation evaluations (Table~\ref{tab:canonical-teacher}). This suggests that paired-view invariance accounts for much of \ours's improvement, with additional gains from a canonical teacher: its consistent visual target aligns representation learning with nominal downstream policy observations.

\endgroup

\begin{table}[t]

\captionsetup{font={small,color=black},labelfont={color=black},skip=4pt}
\centering
\scriptsize
\setlength{\tabcolsep}{3pt}
\renewcommand{\arraystretch}{1.1}
\caption{\textbf{Canonical teacher ablation.} Success rates with canonical vs. randomized teacher targets.}
\label{tab:canonical-teacher}
\begin{tabular}{l*{9}{c}}
\toprule
& \multicolumn{3}{c}{Grasp hammer}
& \multicolumn{3}{c}{Grasp spray bottle}
& \multicolumn{3}{c}{Put bottle in bin} \\
\cmidrule(lr){2-4}\cmidrule(lr){5-7}\cmidrule(lr){8-10}
Method
& \makecell{Real-world\\SR} & \makecell{Nominal\\Sim SR} & \makecell{Sim SR w/\\visual DR}
& \makecell{Real-world\\SR} & \makecell{Nominal\\Sim SR} & \makecell{Sim SR w/\\visual DR}
& \makecell{Real-world\\SR} & \makecell{Nominal\\Sim SR} & \makecell{Sim SR w/\\visual DR} \\
\midrule
\ours (ours)
& \textbf{0.92} & \textbf{0.90} & \textbf{0.92}
& \textbf{0.76} & 0.94 & \textbf{0.76}
& \textbf{0.83} & \textbf{0.94} & \textbf{0.54} \\
\makecell[l]{\ours with randomized\\teacher + student}
& 0.90 & 0.88 & 0.84
& 0.68 & \textbf{0.98} & 0.70
& 0.71 & 0.92 & 0.52 \\
Best baseline
& 0.70 & 0.88 & 0.74
& 0.36 & 0.84 & 0.62
& 0.46 & 0.92 & \textbf{0.54} \\
\bottomrule
\end{tabular}
\vspace{-6pt}
\end{table}

\vspace{-4pt}
\paragraph{Generalization to convolutional backbones.} Our paired distillation recipe is architecture-agnostic. Applying \ours to a ConvNeXt-T backbone achieves a real-world SR of 0.65, substantially outperforming standard co-training on DR data (0.38 SR; Tab.~\ref{tab:abl-234}). Although Vision Transformers yield higher absolute performance (0.84 SR), our objective consistently improves physical transfer across both architectural paradigms.\vspace{-1em}
\paragraph{Representation invariance.} If \ours learns invariance to visual DR, applying DR during policy training should provide no further benefit. Evaluating a frozen \ours encoder confirms this (Tab.~\ref{tab:abl-234}): training the policy on DR renders yields comparable real-world transfer (0.79 DR vs.\ 0.84 clean) and identical performance under visual-DR simulation (0.61 SR).
This suggests that the relevant visual invariance is already encoded in the frozen representation, making additional DR during downstream policy learning unnecessary. 
\textbf{Takeaway:} once visual robustness is encoded in \ours, domain randomization becomes a one-time pretraining cost rather than a per-policy requirement, allowing the frozen encoder to be reused across downstream tasks trained on nominal simulation.\vspace{-1em}

\vspace{-4pt}
\section{Conclusion}\vspace{-6pt}
\label{sec:conclusion}

We presented \ours, a visual encoder for zero-shot sim-to-real transfer trained by self-distilling 6.3M paired nominal and domain-randomized simulation renders. Without requiring real images, or task labels, frozen \ours enables BC policies trained exclusively on clean simulation data to roughly double the real-world success rates of SOTA baselines across dexterous and bimanual platforms on novel tasks. Ablations show that this robustness stems from explicit cross-domain alignment rather than passive exposure to visual randomization, while nominal simulation performance remains a poor predictor of physical transfer. \ours converts visual DR from a task-specific policy-training requirement into a reusable 
representation-pretraining cost: simulation is randomized once to train the encoder, after which new policies can be learned from nominal simulation alone.

\vspace{-4pt}
\paragraph{Limitations and future work.} \ours isolates the visual reality gap, leaving geometric, dynamic, and actuation disparities unaddressed. Future work will extend our paired objective to physical and geometric randomizations, evaluate downstream RL policies, and scale pretraining embodiment diversity—which our analysis highlights as the critical driver of physical generalization.

\section*{Acknowledgments}
We thank Bipasha Sen, Yulin Liu, Qiyang Yan, and Haozhi Qi for reviewing earlier drafts, helping prepare the figures, and contributing to insightful discussions. We also thank \mbox{Avinash Sannanaranagouda} for helping set up the hardware.

\bibliography{iclr2027_conference}
\bibliographystyle{iclr2027_conference}

\appendix

\section{Implementation Details}
\label{app:impl}

\paragraph{Linear action probes}
\label{sec:method-probes}
Closed-loop evaluation at every checkpoint is prohibitively expensive, so checkpoint selection uses only dexterous-hand grasping data. For each checkpoint, we freeze the backbone, extract $\text{[CLS]}$ tokens from center-cropped frames, and fit a ridge-regression probe to predict 28-dimensional simulator actions. Probe fitting and validation use separate episodes from the 20 dexterous-hand pretraining objects, as detailed in Appendix~\ref{app:encoder_pretraining_details}. The probe is retrained from scratch at each checkpoint, with no gradients propagated into the encoder. We select one encoder checkpoint and reuse it across all downstream tasks and embodiments.\vspace{-1em}

\paragraph{Pretraining corpus.} Table~\ref{tab:corpus} gives the exact size of
each domain of the corpus in \S\ref{sec:method-data}. A pair is one clean and
one randomized render of the same frame; the pair count for the
parallel-gripper domain includes all three of its cameras.

\begin{table}[H]
\caption{Pretraining corpus, per embodiment.}
\label{tab:corpus}
\centering
\footnotesize
\setlength{\tabcolsep}{4pt}
\resizebox{\linewidth}{!}{%
\begin{tabular}{lllrr}
\toprule
domain & trajectory source & cameras & episodes & pairs \\
\midrule
dexterous grasping (20 objects) & RL grasps, replayed & head & 10{,}216 & 4{,}425{,}179 \\
parallel-gripper manipulation (5 tasks) & ABC \citep{abc2026} & overhead, 2 wrist & 3{,}615 & 1{,}852{,}485 \\
humanoid loco-manipulation & VLK \citep{wang2026vlk} & head, wrist & 131 & 18{,}324 \\
\midrule
total & & & 13{,}962 & 6{,}295{,}988 \\
\bottomrule
\end{tabular}}
\end{table}

\paragraph{Distillation hyperparameters.} Table~\ref{tab:impl} lists the full
configuration of the encoder distillation.

\begin{table}[H]
\caption{Encoder distillation: implementation details. The auxiliary action
heads ride on detached tokens as gradient-stopped monitors during training;
checkpoint selection uses only the linear probe of
\S\ref{sec:method-probes}.}
\label{tab:impl}
\centering
\footnotesize
\begin{tabular}{ll}
\toprule
component & value \\
\midrule
backbone & pretrained DINOv3 ViT-S+/16 (28.7M, 384-d), fine-tuned end to end \\
input resolution & $224\times416$ (patch grid $14\times26$) \\
views per frame & 2 teacher (clean render) $+$ 8 student (randomized render) \\
crop areas (teacher/student) & $0.80/0.70$ (grasping, ABC); $0.90/0.80$ (humanoid) \\
projection head & 3-layer MLP, 256-d $\ell_2$ bottleneck, weight-normed prototypes \\
prototypes $K$ & $65{,}536$ (one head shared across domains) \\
teacher temperature $\tau_t$ & $0.04$ \\
teacher centering & EMA of the mean teacher logit, momentum $0.9$ \\
student temperature $\tau_s$ & $0.1$ \\
teacher EMA momentum & $0.996\to1$, cosine \\
optimizer & AdamW ($\beta_1{=}0.9$, $\beta_2{=}0.999$), bf16 autocast \\
learning rate & backbone peak $10^{-4}$, layer-wise decay $0.75$; heads $5\times10^{-4}$ \\
schedule & 1.5k-step linear warmup, cosine decay to a $0.01$ floor; 24k steps \\
weight decay & $0.04$ (none on 1-d parameters) \\
gradient clipping & $3.0$ \\
batch & 12 frames/GPU $\times$ 8 GPUs $=$ 96 global, domain-homogeneous \\
checkpoints & every 1{,}000 steps \\
\bottomrule
\end{tabular}
\end{table}

\paragraph{Train-time augmentation (student crops only).} Where a segmentation
mask exists (grasping and ABC), each student crop draws a background recipe:
keep the rendered background, or replace the background segment with a random
photograph \citep{everingham2010pascal}, a random solid colour, or Gaussian
noise. Robot and object pixels are never replaced, and apertures in the
gripper are closed before compositing so no swapped background bleeds through
the hand. The humanoid renders carry no segmentation, so their appearance
variation comes from the re-lit variants alone. All student crops further
receive scale and position jitter of the crop window (an image-space proxy for
camera perturbation) and photometric augmentation: colour jitter, Gaussian
blur, grayscale, and pixel noise. Teacher crops are cropped and normalized
only. Every crop, teacher and student, is re-centred so the manipulated object
remains in view, using the object segmentation where available and a
centre-biased anchor for the humanoid.

\clearpage
\raggedbottom
\section{Experiment Details}
\subsection{Evaluation Platforms and Tasks}
\label{app:robot_setup}

\begin{figure}[H]
\begin{center}
\includegraphics[width=\linewidth]{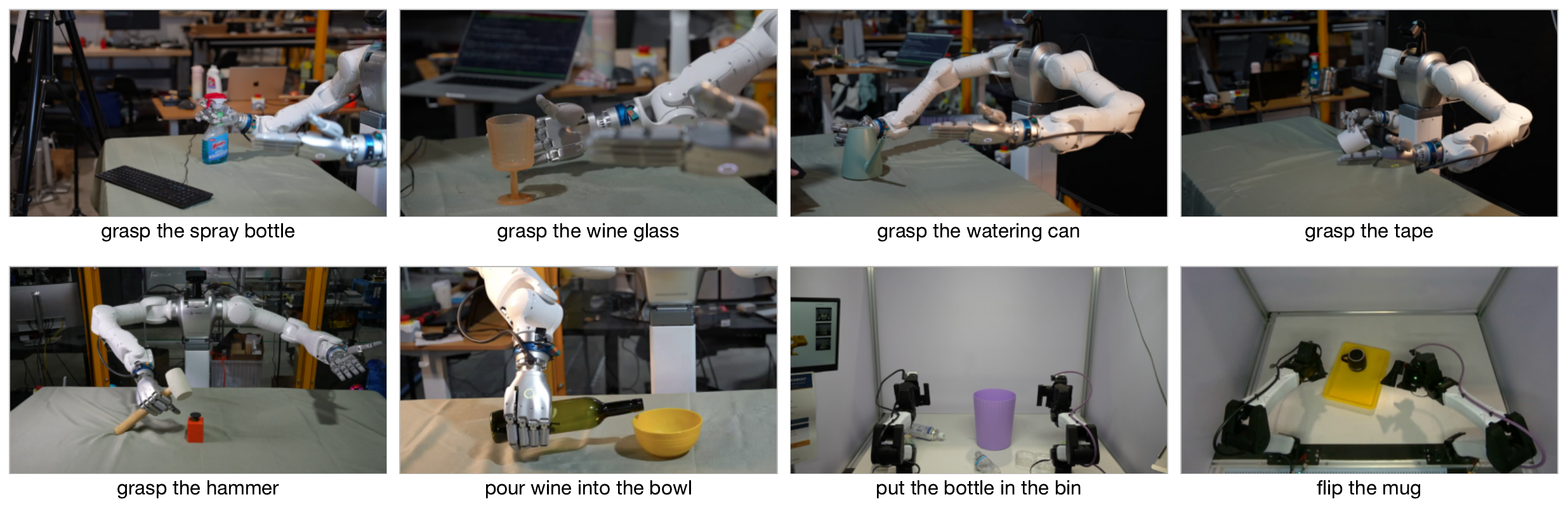}
\end{center}
\caption{Eight real-world evaluation tasks.
\textbf{Top row and bottom left:} the dexterous-hand suite --- grasping the
five unseen objects and the unseen \emph{pour wine into the bowl} task.
\textbf{Bottom right:} the two bimanual parallel-gripper tasks.}
\label{fig:real-tasks}
\end{figure}

Our two real-world evaluation platforms are shown in Fig.~\ref{fig:setups},
and Figure~\ref{fig:real-tasks} shows all eight evaluated tasks.

\paragraph{Dexterous manipulation suite.}
The dexterous platform consists of a 22-DoF SHARPA hand mounted on a 7-DoF Tianji arm, with observations captured from a head-mounted Zed X mini camera.
Policies are trained in IsaacLab~\citep{mittal2025isaac} and deployed on the physical system zero-shot.
The evaluation suite contains five grasping objects---spray bottle, wine glass, watering can, tape, and hammer---with a dedicated BC policy for each object, together with the additional non-grasping task \emph{pour wine into bowl}.
The five evaluation objects are distinct from the 20 objects used during \ours encoder pretraining, and the pouring task and motion are also absent from pretraining.

\paragraph{Parallel-gripper manipulation suite.}
The parallel-gripper platform is a bimanual setup with YAM arms from the ABC benchmark~\citep{abc2026}.
It is simulated in MuJoCo~\citep{todorov2012mujoco} with Isaac rendering.
The evaluation includes two tasks: \emph{put the bottle in the bin} and \emph{flip the mug}.
Both the target objects and task concepts are distinct from the five ABC tasks used during \ours encoder pretraining.

\begin{figure}[H]
\begin{center}
\begin{subfigure}{\linewidth}
\centering
\includegraphics[width=\linewidth]{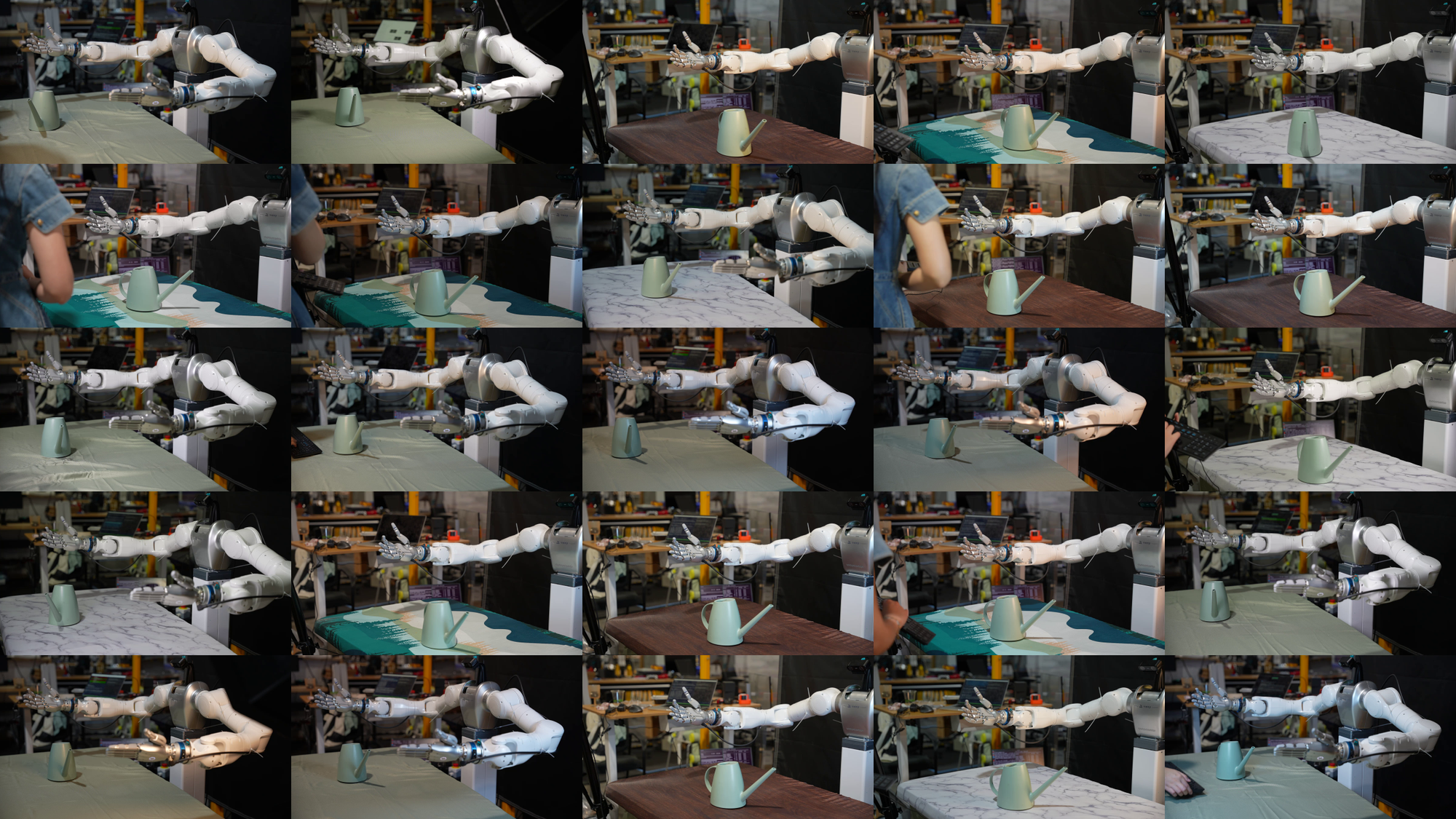}
\subcaption{dexterous hand (watering can)}
\end{subfigure}\\[4pt]
\begin{subfigure}{\linewidth}
\centering
\includegraphics[width=\linewidth]{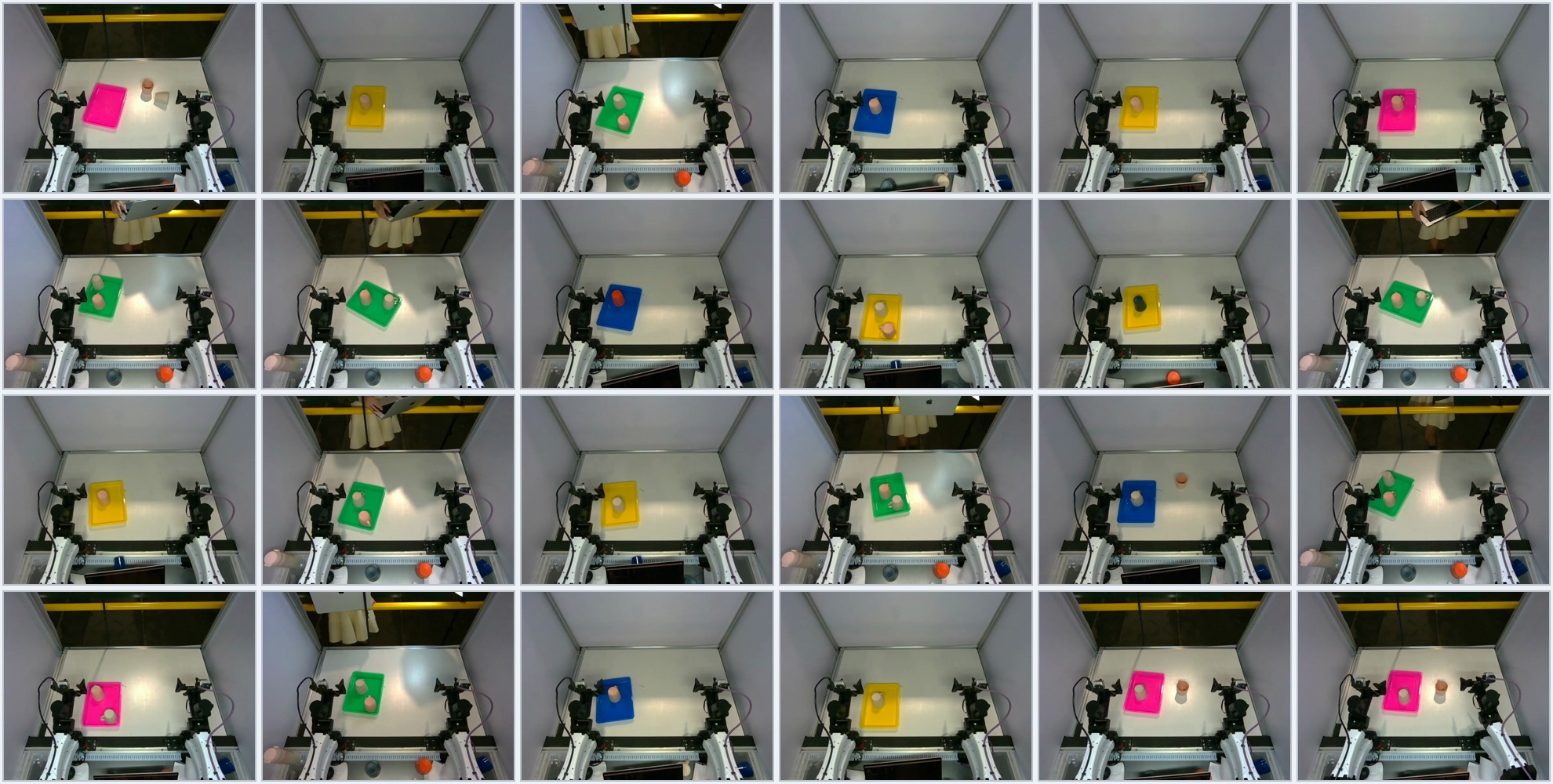}
\subcaption{parallel gripper (mug flipping)}
\end{subfigure}
\end{center}
\caption{Real-world evaluation configurations on the two platforms.}
\label{fig:real-setups}
\end{figure}

\raggedbottom
\subsection{Policy Training Details}
\label{app:policy_training}
\label{app:baseline_details}

All baselines use the same BC policy architecture and training hyperparameters, consisting of a visual encoder followed by a flow-matching action head~\citep{zhou2026patchpolicy}.

We evaluate DINOv3 under three configurations:
\emph{frozen + nominal}, \emph{frozen + DR}, and \emph{finetuned + DR}.
In the first two settings, the visual encoder remains fixed while the BC policy is trained on nominal or domain-randomized simulation renders, respectively.
In \emph{finetuned + DR}, the encoder and BC policy are jointly trained on DR data, corresponding to the standard end-to-end sim-to-real pipeline.

For CAIP, we evaluate \emph{frozen + nominal} and \emph{frozen + DR}.
We keep CAIP frozen because its backbone is over $10\times$ larger than that used by DINOv3 and \ours, making downstream finetuning substantially more computationally expensive.
CAIP has been shown to outperform prior general-purpose and robot-specific visual encoders~\citep{tong2022videomae,oquab2024dinov2,zhai2023sigmoid,tschannen2025siglip2,qwen2026qwen35,nair2023r3m,xiao2022masked,majumdar2023vc1}.

{All baseline policy conditions labeled DR use the same visual randomization scheme as the randomized student views in \ours pretraining, including segmentation-guided background replacement with real photographs and photometric augmentations (Appendix A).}

\begin{figure}[H]
\centering
\captionsetup{font={small,color=black},labelfont={color=black}}
\includegraphics[width=\linewidth,height=0.38\textheight,keepaspectratio]{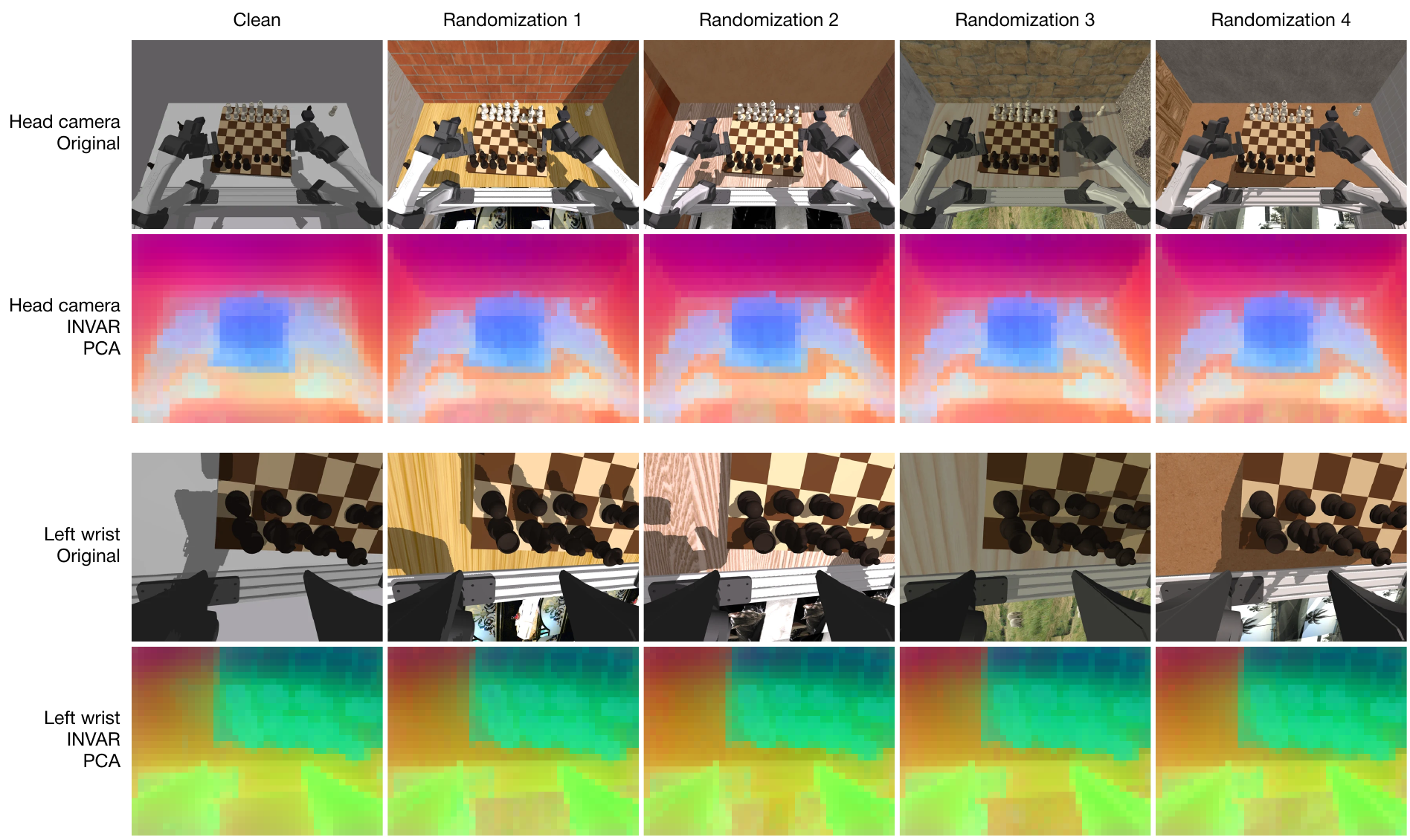}
\caption{\textbf{INVAR preserves similar feature structure across visual randomizations.} Head-camera (top two rows) and left-wrist (bottom two rows) views show the same simulator state under clean and randomized appearances. Each RGB row is followed by its INVAR patch-feature PCA map, using a shared PCA basis and color scale across all views.}
\label{fig:invar-pca-clean-dr}
\end{figure}

\begingroup

\paragraph{Evaluation objective.}
We evaluate sim-to-real generalization of a reusable visual encoder, rather than zero-shot transfer of an action policy across tasks. \ours is pretrained once, then frozen and reused across downstream tasks and embodiments. Each task uses a separate behavior-cloning action head trained on task-specific demonstrations with nominal simulation observations. Evaluation objects and held-out task instances are excluded from encoder pretraining. Thus, the encoder transfers visual invariance to new downstream settings without task-specific visual domain randomization or encoder retraining.
{Figure~\ref{fig:invar-pca-clean-dr} visualizes the learned feature structure under clean and randomized appearances.}

\paragraph{Demonstrations and state coverage.}
Table~\ref{tab:downstream_demo_counts} reports training and held-out validation demonstrations. Only successful simulation rollouts are retained, so counts vary with data-collection success rates. Table~\ref{tab:initial_state_coverage} summarizes initial-state variation; Fig.~\ref{fig:real-setups} illustrates sampled evaluation configurations. These tasks span different demonstration budgets, object geometries, reset distributions, and manipulation behaviors.

\begin{table}[H]
\centering

\captionsetup{font={small,color=black},labelfont={color=black}}
\small
\setlength{\tabcolsep}{5pt}
\caption{Simulation demonstrations per downstream task.}
\label{tab:downstream_demo_counts}
\begin{tabular}{llrr}
\toprule
Embodiment & Task/object & Policy training & Held-out validation \\
\midrule
Dexterous hand & Grasp the spray bottle & 1,600 & 400 \\
Dexterous hand & Grasp the wine glass & 1,300 & 320 \\
Dexterous hand & Grasp the watering can & 230 & 55 \\
Dexterous hand & Grasp the tape & 1,100 & 270 \\
Dexterous hand & Grasp the hammer & 1,600 & 400 \\
Dexterous hand & Pour wine into the bowl & 400 & 100 \\
Parallel gripper & Put the bottle in the bin & 1,700 & 190 \\
Parallel gripper & Flip the mug & 1,800 & 200 \\
\bottomrule
\end{tabular}
\end{table}

\begin{table}[H]
\centering

\captionsetup{font={small,color=black},labelfont={color=black}}
\scriptsize
\setlength{\tabcolsep}{4pt}
\renewcommand{\arraystretch}{1.15}
\caption{Initial-state distribution coverage. Position ranges are in the simulation coordinate frame; pouring ranges denote sampling-region sizes.}
\label{tab:initial_state_coverage}
\begin{tabular}{p{0.21\linewidth}p{0.27\linewidth}p{0.46\linewidth}}
\toprule
Task/object & Position variation & Orientation and additional variation \\
\midrule
Spray bottle, tape & $\pm 5$ cm in X/Y & $\pm 20^\circ$ yaw \\
Wine glass, watering can & $\pm 4$ cm in X/Y & $\pm 10^\circ$ yaw \\
Hammer & $\pm 5$ cm in X/Y & $-10^\circ$ to $+30^\circ$ yaw \\
Pour wine into the bowl & Bottle: $5\times5$ cm; bowl: $3\times5$ cm & $\pm10^\circ$ yaw for both \\
Put the bottle in the bin & Object X: 0.319--0.881 m; Y: $-0.632$--0.633 m & 19 object geometries; $0.9$--$1.1\times$ object scale; $360^\circ$ object yaw. Bin X: 0.57--0.73 m; Y: $\pm0.25$ m; $\pm43^\circ$ yaw; $1.0$--$1.4\times$ scale \\
Flip the mug & Object X: 0.469--0.783 m; Y: $-0.343$--0.347 m & 18 object geometries; $0.9$--$1.1\times$ object scale; $360^\circ$ object yaw subject to valid placement. Tray X: 0.55--0.70 m; Y: $\pm0.30$ m; $\pm14^\circ$ yaw \\
\bottomrule
\end{tabular}
\end{table}

\paragraph{Ablation evaluation.}
We ran three random seeds for both the data-scale and embodiment-diversity ablations (Table~\ref{tab:abl-data}). Real-world success rates for ablation variants are evaluated over 12 rollouts per task.

\paragraph{Matched comparisons.}
For each task, all methods use the same demonstrations, initial-state distributions, object variations, behavior-cloning architecture, and training hyperparameters. Visual randomization and encoder fine-tuning vary only as specified by each baseline condition. These controlled comparisons isolate the contribution of the visual representation and adaptation strategy, rather than differences in demonstration budgets or state coverage.
\endgroup

\begingroup

\subsection{Encoder Pretraining Details}
\label{app:encoder_pretraining_details}
\paragraph{Self-supervised encoder training.}
Self-distillation requires no action labels. Action labels are used only for checkpoint selection through a linear probe and never contribute gradients to the visual encoder.

\paragraph{Checkpoint-selection data and evaluation separation.}
We fit a linear probe to predict 28-dimensional simulator actions using grasping episodes from the 20 dexterous-hand pretraining objects. Each object contributes 32 fitting and eight validation episodes, with six frames per episode (800 episodes and 4,800 frames total). These objects and episodes are separate from downstream evaluation, which includes five unseen grasping objects, the novel pouring task, and parallel-gripper manipulation.

\paragraph{Reuse across embodiments.}
The same checkpoint, selected using only dexterous-hand grasping data, is reused across all embodiments without further encoder training or checkpoint selection. Strong parallel-gripper performance demonstrates transfer beyond the selection domain.

\paragraph{Sensitivity to checkpoint selection.}
The final (24k) checkpoint performs comparably to the selected (20k) checkpoint across all three tasks, with success rates differing by at most 4 percentage points. These results suggest that downstream performance is not highly sensitive to encoder checkpoint selection. See Table~\ref{tab:checkpoint_sensitivity_abc}.

\begin{table}[H]
\centering

\captionsetup{font={small,color=black},labelfont={color=black}}
\scriptsize
\setlength{\tabcolsep}{4pt}
\caption{Encoder checkpoint sensitivity. Success rates in nominal simulation and with visual DR across three tasks.}
\label{tab:checkpoint_sensitivity_abc}
\begin{tabular}{l*{6}{c}}
\toprule
& \multicolumn{2}{c}{Grasp the Spray Bottle} & \multicolumn{2}{c}{Pour Wine into the Bowl} & \multicolumn{2}{c}{ABC Put Bottles} \\
\cmidrule(lr){2-3}\cmidrule(lr){4-5}\cmidrule(lr){6-7}
Encoder checkpoint
& \makecell{Nominal\\Sim SR} & \makecell{Sim SR w/\\visual DR}
& \makecell{Nominal\\Sim SR} & \makecell{Sim SR w/\\visual DR}
& \makecell{Nominal\\Sim SR} & \makecell{Sim SR w/\\visual DR} \\
\midrule
\rowcolor{ourskyblue}
20k (selected) & 0.88 & \textbf{0.56} & \textbf{0.65} & \textbf{0.65} & \textbf{0.94} & 0.76 \\
24k (final) & \textbf{0.92} & 0.54 & \textbf{0.65} & \textbf{0.65} & \textbf{0.94} & \textbf{0.80} \\
\bottomrule
\end{tabular}
\end{table}
\endgroup

\section{Additional Results}
\label{app:tables}
\subsection{Main-experiment full results}

\begin{table}[H]
\caption{Full per-object results for Figure~\ref{fig:main-bars} dexhand tasks.}
\label{tab:main-full}
\centering
\scriptsize
\setlength{\tabcolsep}{4pt}
\renewcommand{\arraystretch}{0.92}

\begin{subtable}{\linewidth}
\centering
\subcaption{Dexterous grasping, \textbf{realworld}.}
\label{tab:dex-real}
\begin{tabular}{lcccccc}
\toprule
 & & \multicolumn{3}{c}{DINOv3} & \multicolumn{2}{c}{CAIP} \\
\cmidrule(lr){3-5}\cmidrule(lr){6-7}
object & \ours (ours) & clean, frozen & DR & DR, frozen & clean & DR \\
\midrule
\texttt{spray\_bottle} & \textbf{0.76} & 0.18 & 0.36 & 0.20 & 0.24 & 0.36 \\
\texttt{wine\_glass}   & \textbf{0.40} & 0.16 & 0.12 & 0.04 & 0.04 & 0.28 \\
\texttt{watering\_can} & \textbf{0.40} & 0.16 & 0.24 & 0.20 & 0.18 & 0.30 \\
\texttt{tape}          & \textbf{0.60} & 0.00 & 0.16 & 0.00 & 0.04 & 0.12 \\
\texttt{hammer}        & \textbf{0.92} & 0.50 & 0.67 & 0.63 & 0.56 & 0.70 \\
\midrule
mean                   & \textbf{0.62} & 0.20 & 0.31 & 0.21 & 0.21 & 0.35 \\
\bottomrule
\end{tabular}
\end{subtable}

\vspace{5pt}
\begin{subtable}{\linewidth}
\centering
\subcaption{Dexterous grasping, \textbf{sim, nominal}.}
\label{tab:dex-nodr}
\begin{tabular}{lcccccc}
\toprule
 & & \multicolumn{3}{c}{DINOv3} & \multicolumn{2}{c}{CAIP} \\
\cmidrule(lr){3-5}\cmidrule(lr){6-7}
object & \ours (ours) & clean, frozen & DR & DR, frozen & clean & DR \\
\midrule
\texttt{spray\_bottle} & \textbf{0.94} & 0.62 & 0.50 & 0.46 & 0.84 & 0.50 \\
\texttt{wine\_glass}   & 0.42 & 0.24 & 0.30 & 0.20 & \textbf{0.64} & 0.52 \\
\texttt{watering\_can} & \textbf{0.58} & 0.28 & 0.44 & 0.30 & 0.14 & 0.30 \\
\texttt{tape}          & \textbf{0.74} & 0.66 & 0.48 & 0.46 & 0.48 & 0.48 \\
\texttt{hammer}        & \textbf{0.90} & 0.70 & 0.88 & 0.72 & 0.68 & 0.84 \\
\midrule
mean                   & \textbf{0.72} & 0.50 & 0.52 & 0.43 & 0.56 & 0.53 \\
\bottomrule
\end{tabular}
\end{subtable}

\vspace{5pt}
\begin{subtable}{\linewidth}
\centering
\subcaption{Dexterous grasping, \textbf{sim, w/ visual DR} (randomised
lighting, materials and camera).}
\label{tab:dex-dr}
\begin{tabular}{lcccccc}
\toprule
 & & \multicolumn{3}{c}{DINOv3} & \multicolumn{2}{c}{CAIP} \\
\cmidrule(lr){3-5}\cmidrule(lr){6-7}
object & \ours (ours) & clean, frozen & DR & DR, frozen & clean & DR \\
\midrule
\texttt{spray\_bottle} & \textbf{0.76} & 0.38 & 0.52 & 0.62 & 0.52 & 0.50 \\
\texttt{wine\_glass}   & \textbf{0.34} & 0.12 & 0.16 & 0.16 & 0.28 & \textbf{0.34} \\
\texttt{watering\_can} & 0.38 & 0.16 & 0.28 & 0.20 & 0.26 & \textbf{0.44} \\
\texttt{tape}          & \textbf{0.62} & 0.34 & 0.36 & 0.50 & 0.36 & 0.42 \\
\texttt{hammer}        & \textbf{0.92} & 0.50 & 0.72 & 0.60 & 0.70 & 0.74 \\
\midrule
mean                   & \textbf{0.60} & 0.30 & 0.41 & 0.42 & 0.42 & 0.49 \\
\bottomrule
\end{tabular}
\end{subtable}

\vspace{5pt}
\end{table}

\begin{table}[H]
\caption{Full per-task for Figure~\ref{fig:main-bars},
\textbf{bimanual parallel gripper}. }
\label{tab:main-full-gripper}
\centering
\scriptsize
\setlength{\tabcolsep}{4pt}
\renewcommand{\arraystretch}{0.92}

\begin{subtable}{\linewidth}
\centering
\subcaption{Parallel-gripper manipulation, \textbf{realworld}.}
\label{tab:abc-real}
\begin{tabular}{lcccccc}
\toprule
 & & \multicolumn{3}{c}{DINOv3} & \multicolumn{2}{c}{CAIP} \\
\cmidrule(lr){3-5}\cmidrule(lr){6-7}
task & \ours (ours) & clean, frozen & DR & DR, frozen & clean & DR \\
\midrule
put bottle in bin & \textbf{0.83} & 0.21 & 0.42 & 0.33 & 0.33 & 0.46 \\
flip mug          & \textbf{0.46} & 0.04 & 0.21 & 0.08 & 0.00 & 0.04 \\
\midrule
mean                             & \textbf{0.65} & 0.13 & 0.32 & 0.21 & 0.17 & 0.25 \\
\bottomrule
\end{tabular}
\end{subtable}

\vspace{5pt}
\begin{subtable}{\linewidth}
\centering
\subcaption{Parallel-gripper manipulation, \textbf{sim, nominal}.}
\label{tab:abc-nominal}
\begin{tabular}{lcccccc}
\toprule
 & & \multicolumn{3}{c}{DINOv3} & \multicolumn{2}{c}{CAIP} \\
\cmidrule(lr){3-5}\cmidrule(lr){6-7}
task & \ours (ours) & clean, frozen & DR & DR, frozen & clean & DR \\
\midrule
put bottle in bin & \textbf{0.94} & 0.60 & 0.86 & 0.80 & 0.90 & 0.92 \\
flip mug          & \textbf{0.64} & 0.50 & 0.60 & 0.60 & 0.54 & \textbf{0.64} \\
\midrule
mean                             & \textbf{0.79} & 0.55 & 0.73 & 0.70 & 0.72 & 0.78 \\
\bottomrule
\end{tabular}
\end{subtable}

\vspace{5pt}
\begin{subtable}{\linewidth}
\centering
\subcaption{Parallel-gripper manipulation, \textbf{sim, w/ visual DR}.}
\label{tab:abc-dr}
\begin{tabular}{lcccccc}
\toprule
 & & \multicolumn{3}{c}{DINOv3} & \multicolumn{2}{c}{CAIP} \\
\cmidrule(lr){3-5}\cmidrule(lr){6-7}
task & \ours (ours) & clean, frozen & DR & DR, frozen & clean & DR \\
\midrule
put bottle in bin & \textbf{0.54} & 0.38 & 0.44 & 0.34 & 0.52 & \textbf{0.54} \\
flip mug          & \textbf{0.48} & 0.44 & 0.46 & 0.46 & 0.42 & 0.44 \\
\midrule
mean                             & \textbf{0.51} & 0.41 & 0.45 & 0.40 & 0.47 & 0.49 \\
\bottomrule
\end{tabular}
\end{subtable}
\end{table}

\clearpage
\begingroup

\subsection{Additional Training Convergence Results}
\label{app:training_convergence}

\paragraph{Policy convergence metric.}
The relative criterion in Table~\ref{tab:dex-convergence} separates convergence speed from final performance; \ours's higher peak implies a stricter absolute target. \ours also converges faster at common absolute thresholds (Table~\ref{tab:policy_convergence_absolute}) and in wall-clock time (Table~\ref{tab:policy_convergence_wall_clock}). Figure~\ref{fig:policy_convergence_curves} shows the corresponding learning curves.

\begin{table}[H]

\captionsetup{font={small,color=black},labelfont={color=black}}
\centering
\setlength{\tabcolsep}{2pt}
\caption{
\textbf{Policy convergence speed.}
Mean epoch at which each method first reaches 90\% of its own peak success rate, averaged across five training runs. Lower is faster.
}
\label{tab:dex-convergence}

\scriptsize
\renewcommand{\arraystretch}{0.9}

\begin{tabular}{lcccccc}
\toprule
& \ours (ours)
& \multicolumn{3}{c}{DINOv3}
& \multicolumn{2}{c}{CAIP} \\

\cmidrule(lr){2-2}
\cmidrule(lr){3-5}
\cmidrule(lr){6-7}

\makecell{\textbf{Mean epoch to}\\\textbf{90\% peak SR} $\downarrow$}
& \makecell{frozen\\ (clean data)}
& \makecell{frozen\\ (clean data)}
& \makecell{finetuned\\ (DR data)}
& \makecell{frozen\\ (DR data)}
& \makecell{frozen\\ (clean data)}
& \makecell{frozen\\ (DR data)} \\
\midrule

sim (nominal)
& \textbf{29.4}
& 61.4
& 54.4
& 44.6
& 56.0
& 54.8 \\

sim (w/ visual DR)
& \textbf{27.6}
& 52.8
& 38.4
& 80.8
& 42.0
& 65.6 \\

\bottomrule
\end{tabular}
\end{table}

\begin{table}[H]

\captionsetup{font={small,color=black},labelfont={color=black}}
\centering
\small
\setlength{\tabcolsep}{7pt}
\caption{\textbf{Convergence to common absolute success thresholds.} Epochs required to reach each success rate (SR); lower is faster. Dashes indicate thresholds not reached during training.}
\label{tab:policy_convergence_absolute}
\begin{tabular}{lccc}
\toprule
Method & SR $\geq 0.40$ & SR $\geq 0.45$ & SR $\geq 0.50$ \\
\midrule
\rowcolor{ourskyblue}
\ours (ours; frozen, clean) & \textbf{18} & \textbf{25} & \textbf{27} \\
DINOv3 (frozen, clean) & --- & --- & --- \\
DINOv3 (fine-tuned, DR) & 59 & --- & --- \\
DINOv3 (frozen, DR) & 50 & 91 & 134 \\
CAIP (frozen, clean) & 77 & --- & --- \\
CAIP (frozen, DR) & 65 & 109 & --- \\
\bottomrule
\end{tabular}
\end{table}

\paragraph{Amortized encoder pretraining cost.}
These comparisons exclude one-time encoder pretraining. Reusing the frozen encoder across $N$ tasks reduces its per-task cost to $C_{\mathrm{pre}}/N$, while clean-simulation training and faster policy convergence benefit each new task.

\begin{table}[H]

\captionsetup{font={small,color=black},labelfont={color=black}}
\centering
\scriptsize
\setlength{\tabcolsep}{3pt}
\caption{\textbf{Policy convergence speed.} Wall-clock time (hours) to reach 90\% of each method's own peak success rate. Lower is faster.}
\label{tab:policy_convergence_wall_clock}
\begin{tabular}{l>{\columncolor{ourskyblue}}cccccc}
\toprule
& \ours (ours) & \multicolumn{3}{c}{DINOv3} & \multicolumn{2}{c}{CAIP} \\
\cmidrule(lr){2-2}\cmidrule(lr){3-5}\cmidrule(lr){6-7}
\textbf{Hours to} & frozen & frozen & finetuned & frozen & frozen & frozen \\
\textbf{90\% peak SR $\downarrow$} & (clean data) & (clean data) & (DR data) & (DR data) & (clean data) & (DR data) \\
\midrule
sim (nominal) & \textbf{3.1} & 6.2 & 11.3 & 6.5 & 18.5 & 22.0 \\
sim (w/ visual DR) & \textbf{2.9} & 5.3 & 8.0 & 11.8 & 13.8 & 26.3 \\
\bottomrule
\end{tabular}
\end{table}

\endgroup

\clearpage
\begingroup

\subsection{Cross-Embodiment Evaluation Details and Visualizations}
\label{app:cross_embodiment_attention}
\setlength{\intextsep}{4pt}

\begin{figure}[H]

\captionsetup{font={small,color=black},labelfont={color=black},skip=3pt}
\captionsetup[subfigure]{font={scriptsize,color=black},labelfont={color=black},skip=2pt}
\centering
\begin{subfigure}{0.94\linewidth}
\includegraphics[page=1,width=\linewidth]{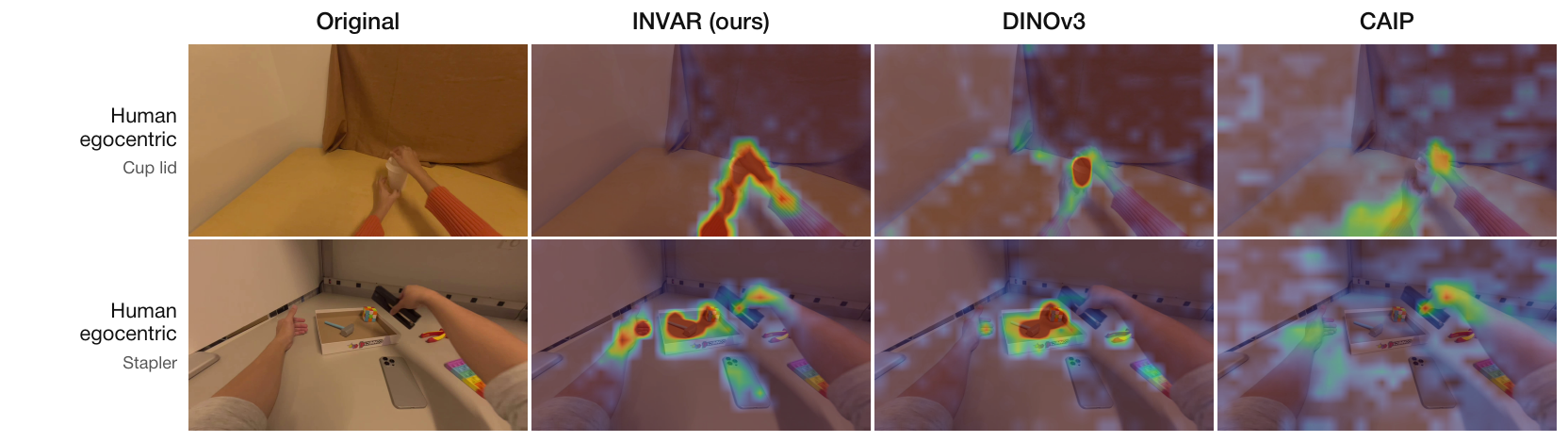}
\caption{Human egocentric observations from EgoDex~\citep{egodex}.}
\label{fig:cross_attention_human}
\end{subfigure}

\smallskip
\begin{subfigure}{0.94\linewidth}
\includegraphics[page=2,width=\linewidth]{figs/attention_panels.pdf}
\caption{Allegro: HuDOR example video~\citep{guzey2024hudor}; Wuji/G1: WB-WAM Self-Collected dataset~\citep{qin2026wbwamheterogeneousbodyhandpretraining}.}
\label{fig:cross_attention_hands}
\end{subfigure}
\caption{Cross-embodiment attention maps.}
\label{fig:cross_attention}
\end{figure}

\begin{figure}[H]

\captionsetup{font={small,color=black},labelfont={color=black},skip=3pt}
\centering
\begin{minipage}{0.94\linewidth}
\includegraphics[page=3,width=\linewidth]{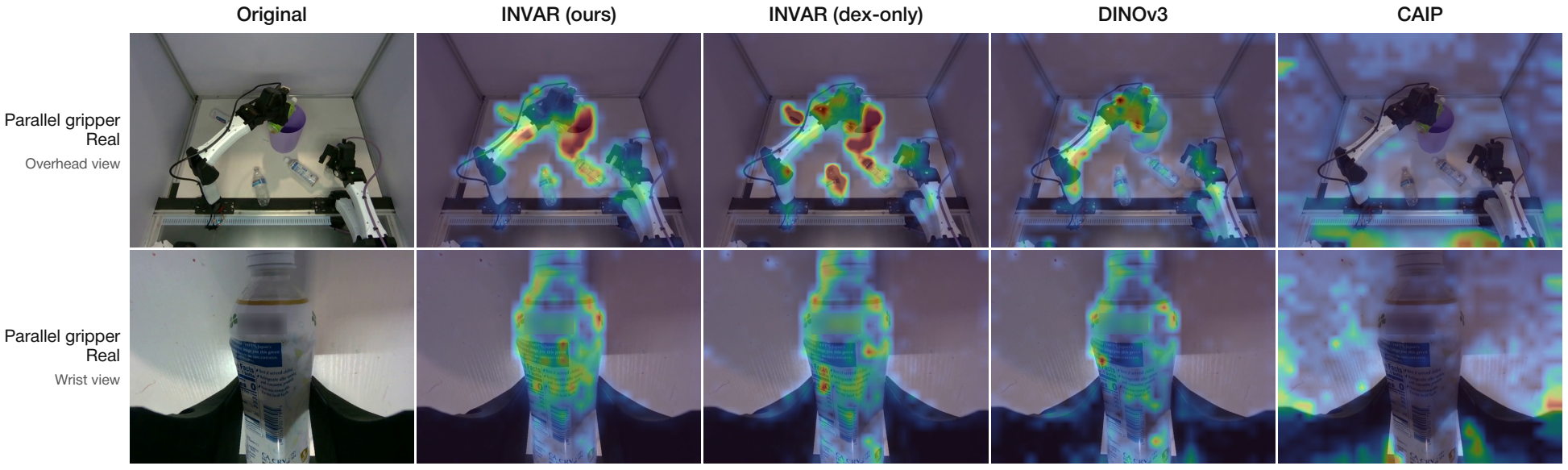}
\end{minipage}
\caption{Dexhand-only INVAR retains object-focused attention on real-world parallel-gripper observations despite no parallel-gripper encoder pretraining, with less diffuse background attention than DINOv3 and CAIP.}
\label{fig:cross_attention_gripper}
\end{figure}

\clearpage
\paragraph{Franka manipulation.}
RoboMimic/robosuite Square and Stack introduce an unseen Franka Panda arm and third-person camera viewpoint. All encoders are frozen, with matched flow-based action heads, external/wrist RGB and proprioceptive inputs, training demonstrations, and initial states. Each task uses 100 simulation episodes per method.

\paragraph{Dexterous-hand-to-gripper transfer.}
We pretrain INVAR exclusively on dexterous-hand data from the SHARPA--Tianji configuration, then freeze the encoder and train an action head for \textit{put bottle in bin} using bimanual YAM parallel-gripper arms. Evaluation uses 50 simulation episodes and 24 real-world rollouts per method. Despite no parallel-gripper encoder pretraining, the encoder attends to bottles, the bin, and robot arms, with stronger bottle/bin focus and less diffuse background attention than DINOv3 and CAIP (Fig.~\ref{fig:cross_attention_gripper}).

\paragraph{Qualitative examples.}
Figure~\ref{fig:cross_attention} compares attention on identical observations from human egocentric videos in EgoDex, Allegro-hand examples from HuDOR, and Wuji hands on Unitree G1 from WB-WAM. We also evaluated attention on real Franka recordings from DROID~\citep{khazatsky2024droid} and simulated Franka observations from RoboMimic/robosuite~\citep{robomimic2021,robosuite2020}. WB-WAM cart-pushing and bed-making examples extend this analysis beyond tabletop manipulation to humanoid locomanipulation. Across these observations, INVAR exhibits more object- and interaction-focused attention than DINOv3 and CAIP.

\paragraph{Scaling pretraining.}
These results demonstrate encoder reuse beyond pretraining embodiments. When additional coverage is needed, all encoder pretraining data are generated in simulation, enabling inexpensive dataset expansion without real-world data collection. The resulting visual representations can then be reused across downstream tasks and embodiments.

\endgroup

\subsection{Additional analysis results}

\begin{figure}[H]
\begin{center}
\includegraphics[width=\linewidth]{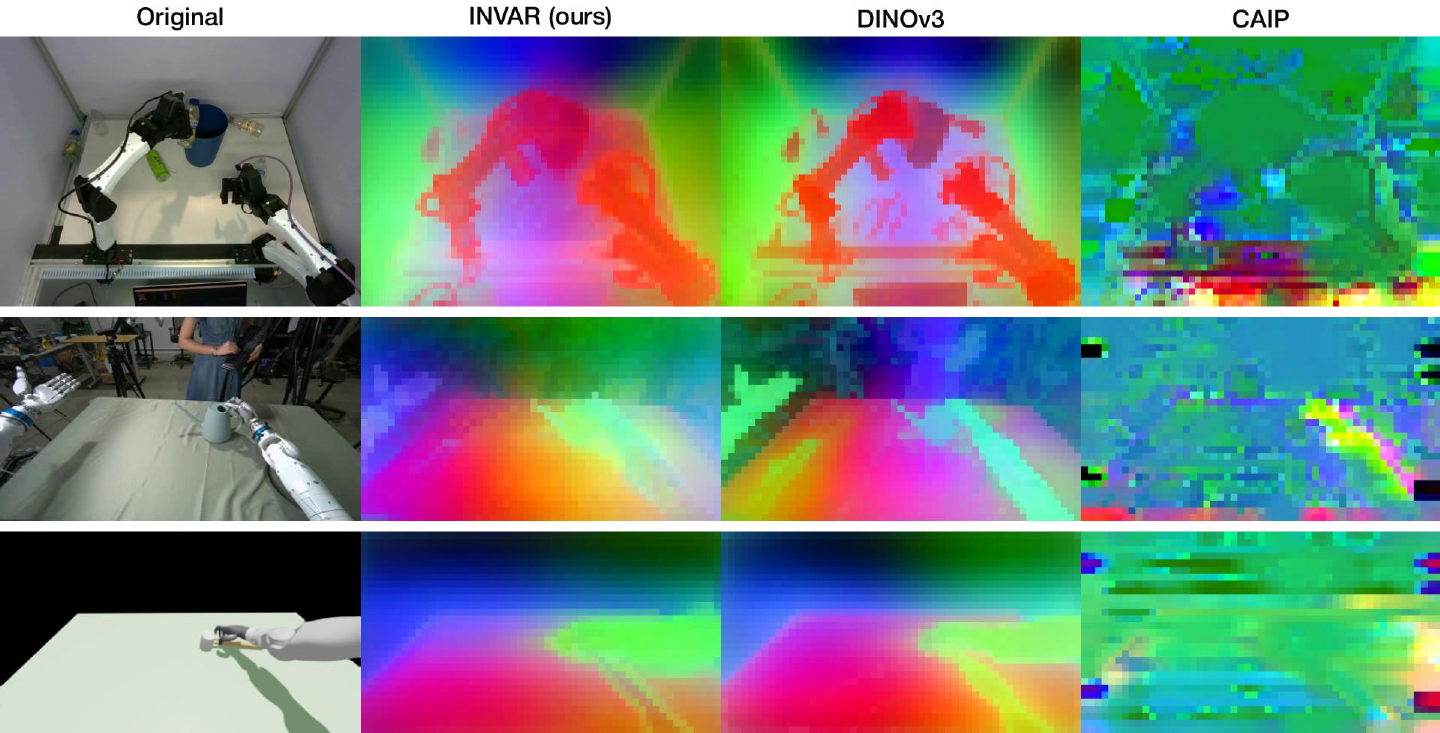}
\end{center}
\caption{
\textbf{Patch-level feature PCA under appearance shifts.}
Top three PCA components of frozen patch features for a real parallel-gripper rollout (top), a real dexterous-hand rollout (middle), and a clean simulation render (bottom), with the basis fit per clip.
With \ours, cast shadows in each scene blend into the surrounding background feature region; in the middle row, the human bystander in the background is similarly suppressed, while the robot and manipulated object remain distinct.
In contrast, DINOv3 assigns separate feature regions to these appearance nuisances, while CAIP produces spatially fragmented features.
}

\label{fig:pca-panels}
\end{figure}

\subsubsection{Frozen-representation probes and position-code collapse}
\label{app:probes}
\label{app:position-collapse}

Table~\ref{tab:probes} quantifies the qualitative analysis of
\S\ref{sec:exp-analysis} with four standard frozen-feature probes, comparing
\ours against stock DINOv3, CAIP, and a variant of our distillation that adds
DINOv3's masked-patch (iBOT) loss. \emph{ImageNet linear} trains a linear
classifier on frozen features (DINOv2 protocol; general semantics retained);
\emph{NYU-Depth} reads metric depth out of frozen patch tokens with a linear
head (geometry retained); \emph{DAVIS} propagates a first-frame object mask
through a video purely by patch nearest neighbors (temporal correspondence,
the property policy heads consume); and the \emph{clean$\leftrightarrow$DR
matching} probe measures exactly what the distillation trains for --- each DR
patch must find its pixel-aligned counterpart in the clean render --- with a
derangement control (\emph{content gap}: aligned minus shuffled-episode
accuracy) that separates content-based invariance from degenerate position
codes.

Three observations. First, \ours buys its invariance cheaply: relative to the
stock encoder it gives up $6.5$ points of ImageNet linear accuracy,
$0.06$\,m of depth RMSE, and $8.6$ DAVIS points, while raising clean/DR
matching from $0.76$ to $0.90$ with the largest genuine content gap
($0.27$). Second, CAIP trails every probe by a wide margin despite its
$10\times$ larger backbone --- its features are neither general nor
DR-invariant, consistent with its policy results. Third, the iBOT-recipe
variant appears to win the matching probe with a perfect $1.00$, but its
content gap of $0.005$ exposes the score as a position code rather than
content correspondence (analyzed below); it also pays
the largest temporal-correspondence penalty (DAVIS $42.1$). This trade-off is
why \ours distills at the CLS level on paired renders rather than with
masked-patch objectives.

\begin{table}[H]
\caption{Frozen-representation probes. IN1k = ImageNet-1k linear top-1
(\%, $\uparrow$); NYU = monocular-depth linear probe (RMSE in m,
$\downarrow$; $\delta_1$, $\uparrow$); DAVIS = semi-supervised label
propagation (J\&F, $\uparrow$); clean$\leftrightarrow$DR = patch-matching
accuracy at radius 1 on pixel-aligned pairs and its content gap (both
$\uparrow$; high accuracy with gap $\approx 0$ indicates position-code
collapse, marked $^{\dagger}$).}
\label{tab:probes}
\centering
\scriptsize
\setlength{\tabcolsep}{3pt}
\begin{tabular}{lcccccc}
\toprule
 & IN1k lin. & NYU RMSE & NYU $\delta_1$ & DAVIS J\&F & DR acc. & content gap \\
\midrule
\rowcolor{ourskyblue}
\ours (ours) & 72.2 & 0.513 & 0.796 & 60.8 & \textbf{0.898} & \textbf{0.272} \\
DINOv3 (frozen)          & \textbf{78.7} & \textbf{0.449} & \textbf{0.850} & \textbf{69.4} & 0.763 & 0.181 \\
CAIP                     & 30.7 & 0.851 & 0.550 & 43.1 & 0.482 & 0.146 \\
\ours (ours) + masked-patch (iBOT)   & 74.3 & 0.569 & 0.744 & 42.1 & 1.000$^{\dagger}$ & 0.005 \\
\bottomrule
\end{tabular}
\end{table}

\begin{figure}[H]
\begin{center}
\includegraphics[width=0.75\linewidth]{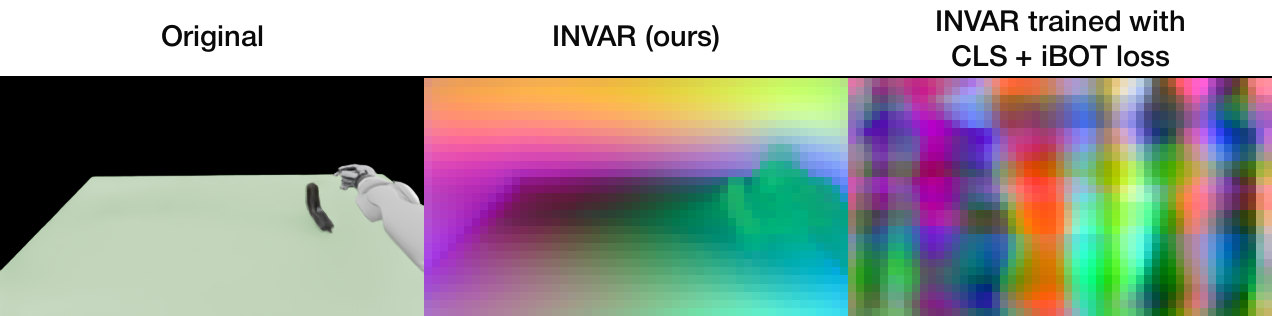}
\end{center}
\caption{Patch-feature PCA (top-3 components, basis fit per encoder over
the clip) on a domain-randomized drill frame. \ours produces a smooth
scene-geometry map in which the arm and object carry their own feature
directions. \ours trained with the CLS + iBOT loss instead renders a
repeating position lattice that ignores the arm and object, i.e.\ the patch
embedding encodes grid coordinates rather than content.}
\label{fig:pca-collapse}
\end{figure}

\paragraph{Position-code collapse under masked-patch objectives.}
Evidence for the analysis in \S\ref{sec:exp-analysis}: adding DINOv3's
masked-patch (iBOT) loss to the paired distillation makes the patch tokens
degenerate into \emph{position codes} on our domain-randomized corpus. The
iBOT-recipe encoders score a perfect $1.00$ on the clean$\leftrightarrow$DR
matching probe of Table~\ref{tab:probes} but retain essentially the same
accuracy when the clean frame is swapped for one from a \emph{different
episode}: their content gap is $0.000$--$0.005$, versus $0.27$ for \ours and
$0.18$ for stock DINOv3. The collapsed patch embeddings exhibit high
cross-image similarity at identical grid locations (cosine $0.97$ over 64
frames; stock $0.82$, \ours-family $0.68$) but near-orthogonality across
locations within a single image ($0.06$, vs.\ $0.60$ for DINOv3): the
features encode location over semantics, which is why cross-domain matching
succeeds even between misaligned episodes. Figure~\ref{fig:pca-collapse}
visualizes the collapse as a static coordinate lattice devoid of semantic
content.

\subsection{Encoder ablations}

\begin{figure}[H]
\begin{center}
\includegraphics[width=\linewidth]{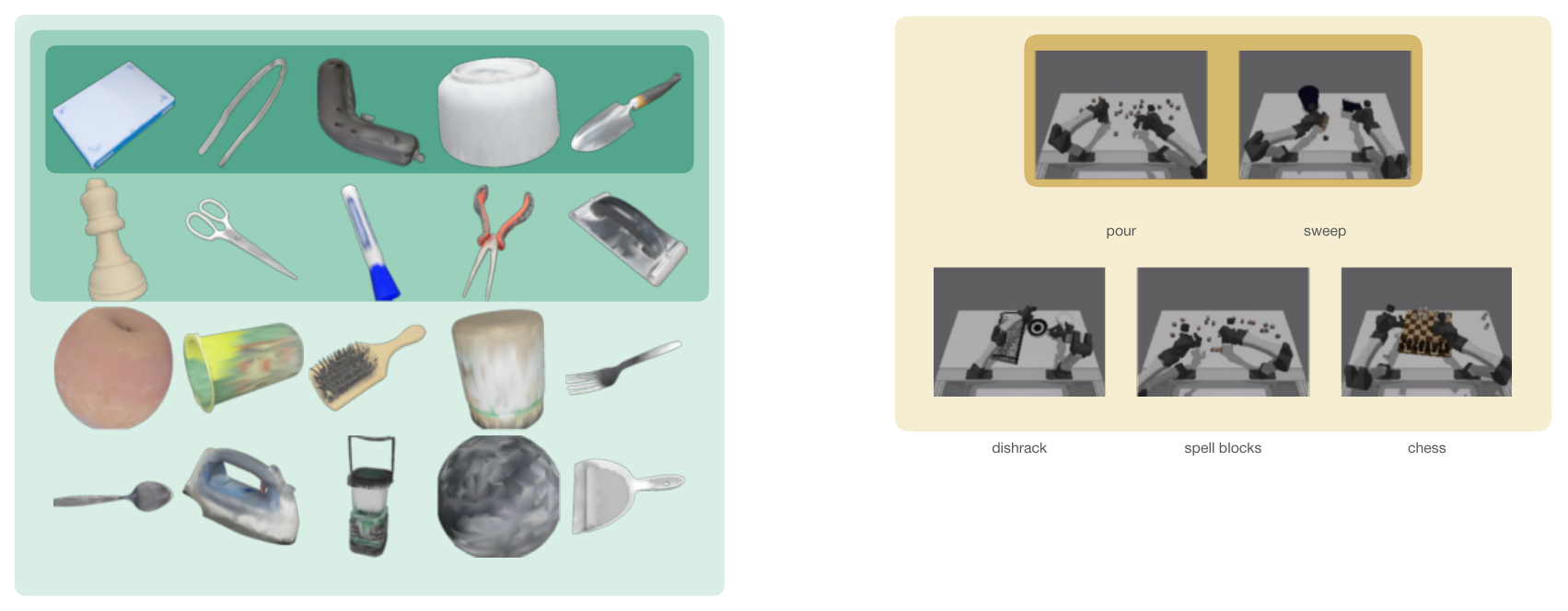}
\end{center}
\caption{The corpus contents behind the two per-embodiment diversity axes of
the data ablation: the 20 dexhand objects (\textbf{left}) and the 5 gripper
tasks (\textbf{right}), with each smaller corpus drawn as a nested chip
(5 $\subset$ 10 $\subset$ 20 objects; pour+sweep $\subset$ 5 tasks). The
success rates of the resulting frozen encoders are in
Table~\ref{tab:abl-diversity}.}
\label{fig:abl-diversity}
\end{figure}

\begin{table}[H]
\caption{Encoder ablations. {Symmetric-DR derives teacher and student views from a shared randomized render (including the same background replacement), with cropping and photometric augmentations.}}
\label{tab:ablations}
\begin{center}
\small
\resizebox{\linewidth}{!}{%
\begin{tabular}{llccccccccc}
\toprule
 & & \multicolumn{3}{c}{real} & \multicolumn{3}{c}{sim nominal}
 & \multicolumn{3}{c}{sim w/ DR} \\
\cmidrule(lr){3-5}\cmidrule(lr){6-8}\cmidrule(lr){9-11}
axis & encoder & dex & grip & \textbf{avg} & dex & grip & \textbf{avg}
 & dex & grip & \textbf{avg} \\
\midrule
\rowcolor{ourskyblue}
 & \ours (ours) & 0.84 & 0.83 & \textbf{0.84} & 0.96 & 0.94 & 0.95 & 0.67 & 0.54 & \textbf{0.61} \\
 & \ours (ours) enc., DR BC data & 0.83 & 0.75 & 0.79 & 0.80 & 0.90 & 0.85 & 0.69 & 0.52 & \textbf{0.61} \\
\midrule
embodiment & no humanoid & 0.71 & 0.67 & 0.69 & 0.84 & 0.92 & 0.88 & 0.62 & 0.48 & 0.55 \\
\midrule
objects, dexhand & 20 objects & 0.63 & \nodata & 0.63 & 0.96 & \nodata & \textbf{0.96} & 0.54 & \nodata & 0.54 \\
 & 10 objects & 0.58 & \nodata & 0.58 & 0.88 & \nodata & 0.88 & 0.55 & \nodata & 0.55 \\
 & 5 objects & 0.54 & \nodata & 0.54 & 0.84 & \nodata & 0.84 & 0.52 & \nodata & 0.52 \\
\midrule
tasks, gripper & 5 tasks & \nodata & 0.58 & 0.58 & \nodata & 0.96 & \textbf{0.96} & \nodata & 0.44 & 0.44 \\
 & 2 tasks & \nodata & 0.50 & 0.50 & \nodata & 0.94 & 0.94 & \nodata & 0.44 & 0.44 \\
\midrule
data scale & 50\% of pairs & 0.71 & 0.67 & 0.69 & 0.89 & 0.90 & 0.90 & 0.63 & 0.46 & 0.55 \\
 & 25\% of pairs & 0.58 & 0.50 & 0.54 & 0.90 & 0.94 & 0.92 & 0.61 & 0.40 & 0.51 \\
\midrule
algorithm & {symmetric-DR} & 0.42 & 0.42 & 0.42 & 1.00 & 0.88 & 0.94 & 0.46 & 0.40 & 0.43 \\
\midrule
backbone & ConvNeXt-T, ours & 0.63 & 0.67 & 0.65 & 0.93 & 1.00 & \textbf{0.97} & 0.63 & 0.52 & 0.58 \\
 & ConvNeXt stock, unfroz.$+$DR & 0.42 & 0.33 & 0.38 & 0.51 & 0.94 & 0.73 & 0.47 & 0.30 & 0.39 \\
\bottomrule
\end{tabular}}
\end{center}
\end{table}

\end{document}